\documentclass{article} 
\usepackage{iclr2027_conference,times}

\usepackage{amsmath,amsfonts,bm}

\def\eqref#1{equation~\ref{#1}}

\def\1{\bm{1}}

\DeclareMathAlphabet{\mathsfit}{\encodingdefault}{\sfdefault}{m}{sl}
\SetMathAlphabet{\mathsfit}{bold}{\encodingdefault}{\sfdefault}{bx}{n}

\usepackage{hyperref}
\usepackage{booktabs}
\usepackage{wrapfig}
\usepackage{graphicx}
\usepackage{subcaption}
\usepackage{url}
\usepackage{enumitem}

\usepackage{multirow}
\usepackage{xcolor}
\usepackage[table]{xcolor}

\usepackage{rotating}
\usepackage{adjustbox}

\title{Hyan: State-Adaptive Hidden Perturbations\\for Efficient Ensemble Weather Forecasting}

\iclrfinalcopy

\author{%
  \textbf{Tengyuan Liu, Lei Liu, Hongwei Zhao, Jiahui Huang}\\
  \textbf{Yuxuan Dai, Ruibo Guo, Xiaoning Yu, Bin Li}%
  \thanks{Corresponding authors.}\\
  School of Information Science and Technology\\
  University of Science and Technology of China\\
  Hefei, 230026, China\\
    \texttt{\{tengyuanliu, jiahuihuang, phoenixa, }\\
  \texttt{\hspace*{1ex}ruiboguo, xiaoningyu\}@mail.ustc.edu.cn}\\
  \texttt{\{liulei13, hwzhao, binli\}@ustc.edu.cn}
}

\begin{document}

\maketitle

\begin{abstract}
Reliable weather forecasting requires both accurate predictions and
calibrated uncertainty estimates, yet diffusion-based ensemble methods
often incur high inference costs due to iterative sampling.
We propose Hyan, an efficient ensemble weather forecasting model
that generates stochastic forecasts through state-adaptive
perturbations of intermediate representations, and Hyan DE, its
deep-ensemble variant. At each injection layer, a lightweight
bottleneck network predicts mixing coefficients from local latent
features, producing spatially varying perturbations conditioned on
the atmospheric state. Hyan requires only one forward pass per
ensemble member at each forecast step. On WeatherBench2 at
$1.5^\circ$ resolution, Hyan DE reduces CRPS by an average of
8.22\% relative to IFS ENS over the first five forecast days and
achieves performance competitive with ArchesWeatherGen at only
10.51\% of its inference cost. Ablation experiments support the
benefits of state conditioning, while visualizations show that
perturbation intensity exhibits distinct spatial patterns across
initialization times, with some correspondence to the underlying
atmospheric state. Typhoon track experiments further demonstrate
Hyan's generalization to extreme weather conditions.

\end{abstract}

\section{Introduction}

\begin{wrapfigure}{r}{0.5\textwidth}
    \vspace{-1cm}
    \centering
    \includegraphics[width=\linewidth]{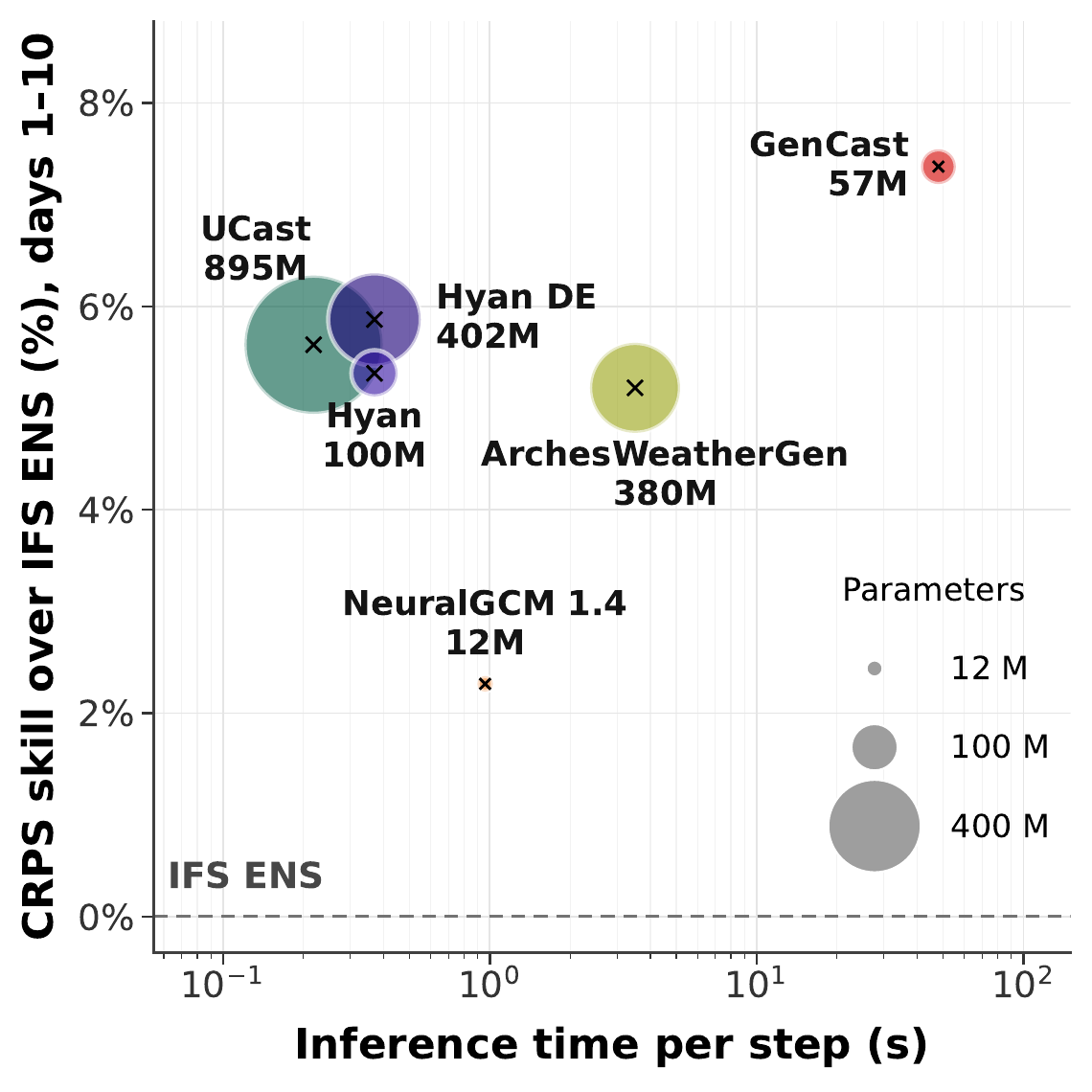}
    \vspace{-0.9cm}
    \caption{\textbf{Performance–efficiency comparison.} GenCast, ArchesWeatherGen, NeuralGCM, UCast, Hyan, and Hyan DE are evaluated in terms of CRPS and inference speed (A100). }
    \label{fig:radar}
    \vspace{-0.5cm}
\end{wrapfigure}

Recent advances in AI-based weather prediction (AIWP) have led to substantial improvements in deterministic forecasting. On several benchmarks, AIWP models have matched or surpassed
the forecast skill of operational numerical weather prediction
(NWP) systems, such as the European Centre for Medium-Range
Weather Forecasts' Integrated Forecasting System (ECMWF IFS)
~\citep{bi2023accurate,lam2023learning}. Nevertheless, atmospheric evolution is inherently nonlinear and chaotic, making forecast uncertainty unavoidable~\citep{lorenzelli2014essence}. Models trained with deterministic losses tend to learn the conditional mean rather than the full conditional distribution, resulting in increasingly smooth forecasts that may miss small-scale signals and extreme events at longer lead times~\citep{ben2024rise,bonavita2024some}. Ensemble forecasting, which generates multiple plausible future trajectories, is therefore essential for representing forecast uncertainty and supporting risk-sensitive decisions~\citep{bauer2015quiet}.

Generative ensemble forecasting represents forecast uncertainty through stochastic sampling. Diffusion models learn conditional distributions of future atmospheric states from reanalysis data, but iterative denoising makes sampling costly for high-dimensional global fields, especially for large ensembles~\citep{song2023consistency,price2025gencast}. To reduce this cost, recent studies inject random noise directly into forecasting networks, generating each member in a single forward pass per forecast step. For example, \citet{alet2025skillful} use adaptive layer normalization (AdaLN)~\citep{peebles2023scalable} to apply spatially shared, noise-driven modulation. However, most existing methods do not explicitly account for the state-dependent and spatially heterogeneous structure of atmospheric uncertainty~\citep{zhang2003effects,selz2015upscale}, which may limit their ability to represent the conditional distribution and produce skillful probabilistic forecasts.

In this work, we propose a state-adaptive noise injection
method for efficient ensemble weather forecasting. At each
injection layer, a lightweight low-dimensional bottleneck network
uses local latent features to predict mixing coefficients for
combining intermediate representations with stochastic noise.
This design produces state-dependent and spatially varying
perturbations while adding only a small number of parameters.
Building on this method, we develop Hyan and its deep-ensemble
variant, Hyan DE. Both generate each ensemble member with a
single forward pass per forecast step, without iterative
diffusion sampling. On WeatherBench2 at $1.5^\circ$ resolution,
Hyan DE reduces CRPS by an average of 8.22\% relative to IFS ENS
over the first five forecast days and outperforms ArchesWeatherGen
in CRPS at only 10.51\% of its inference cost, as summarized in Fig.~\ref{fig:radar}.

The main contributions are summarized as follows:
\begin{itemize}
    \item We propose Hyan, an efficient ensemble weather
    forecasting architecture that uses state-adaptive,
    layer-wise noise injection to generate each ensemble member
    with a single forward pass per forecast step.

    \item On WeatherBench2 at $1.5^\circ$ resolution, Hyan DE
    reduces CRPS by an average of 8.22\% relative to IFS ENS
    over the first five forecast days and achieves performance
    competitive with ArchesWeatherGen at only 10.51\% of its
    inference cost.

    \item Ablation experiments show that the gains come from state-adaptive
    noise, since a state-independent perturbation degrades CRPS, and
    visualizations show that the learned modulation is related to the input
    state distribution.
\end{itemize}

\section{Related Work}

Deep learning has substantially advanced deterministic weather
forecasting in recent years. Representative models include
FourCastNet~\citep{pathak2022fourcastnet},
Pangu-Weather~\citep{bi2023accurate},
GraphCast~\citep{lam2023learning},
FuXi~\citep{chen2023fuxi},
FengWu~\citep{chen2025operational},
Aurora~\citep{bodnar2025foundation},
AIFS-Single~\citep{moldovan2026aifs}, and
others~\citep{nguyen2023climax,nguyen2024scaling,chen2025va}.
In their deterministic formulations, these models achieve
strong forecast skill but provide point predictions, rather than
explicitly characterizing the conditional distribution of future
atmospheric states.

Complementing these advances, physically structured models
incorporate physical constraints into the modeling of atmospheric
evolution. ClimODE~\citep{verma2024climode} and
PASSAT~\citep{zheng2025physics} integrate physical constraints
into continuous-time formulations while retaining deterministic
point predictions. NeuralGCM~\citep{kochkov2024neural} combines a
differentiable dynamical core with learned physical
parameterizations, with its stochastic variant further extending
this hybrid modeling approach to ensemble forecasting.

Generative models characterize forecast uncertainty by sampling
plausible future atmospheric states. GenCast~\citep{price2025gencast},
ArchesWeatherGen~\citep{couairon2026archesweathergen}, and
ERDM~\citep{cachay2025elucidated} employ diffusion-based approaches
for ensemble generation and demonstrate strong probabilistic
forecast skill. OmniCast~\citep{nguyen2026omnicast} combines masked
latent modeling with diffusion-based denoising to jointly generate
future states across space and time, mitigating autoregressive
error accumulation and enabling stable long-term rollouts.
Despite advances in sampling efficiency, iterative denoising
remains a source of computational overhead for diffusion-based
forecasting, particularly when generating large ensembles.

Recent methods, including AIFS-CRPS~\citep{lang2026aifs},
FGN~\citep{alet2025skillful},
FourCastNet 3~\citep{bonev2025fourcastnet},
Aurora 1.5~\citep{weyn2026aurora}, and
UCast~\citep{cachay2026u}, enable efficient ensemble forecasting
without iterative diffusion sampling. These methods improve the
practical efficiency of probabilistic forecasting while retaining
the ability to represent forecast uncertainty. Building on this
direction, Hyan introduces channel-adaptive latent perturbations
conditioned on local atmospheric states. In autoregressive roll-outs, we observe that the forecast-error
distribution tends to vary with the input state distribution. We therefore
condition the injected perturbation on the input state, so that the mechanism
adapts perturbations not only to the atmospheric state but also to individual
latent channels, enabling finer-grained uncertainty modeling while requiring
only a single forward pass per ensemble member at each forecast step.

\section{Preliminaries}
\subsection{Problem Formulation}

Let $\mathbf{x}_t \in \mathbb{R}^{C \times H \times W}$ denote
the atmospheric state at time $t$, where $C$ is the number of
atmospheric channels and $H$ and $W$ are the spatial grid
dimensions. We use a $121 \times 240$ grid at $1.5^\circ$
resolution. Given two consecutive atmospheric states,
$\mathbf{x}_{t-1:t} = (\mathbf{x}_{t-1}, \mathbf{x}_t)$,
our goal is to learn the conditional distribution
\[
p(\mathbf{x}_{t+1} \mid \mathbf{x}_{t-1:t}).
\]
This formulation represents uncertainty in future atmospheric
states conditioned on the available inputs.

At inference time, the model generates forecast trajectories
autoregressively. It first samples $\hat{\mathbf{x}}_{t+1}$
conditioned on $\mathbf{x}_{t-1:t}$, then samples
$\hat{\mathbf{x}}_{t+2}$ conditioned on
$(\mathbf{x}_t, \hat{\mathbf{x}}_{t+1})$, and continues this
process over subsequent forecast steps.

\begin{figure*}[t]
    \centering
    \includegraphics[width=\textwidth]{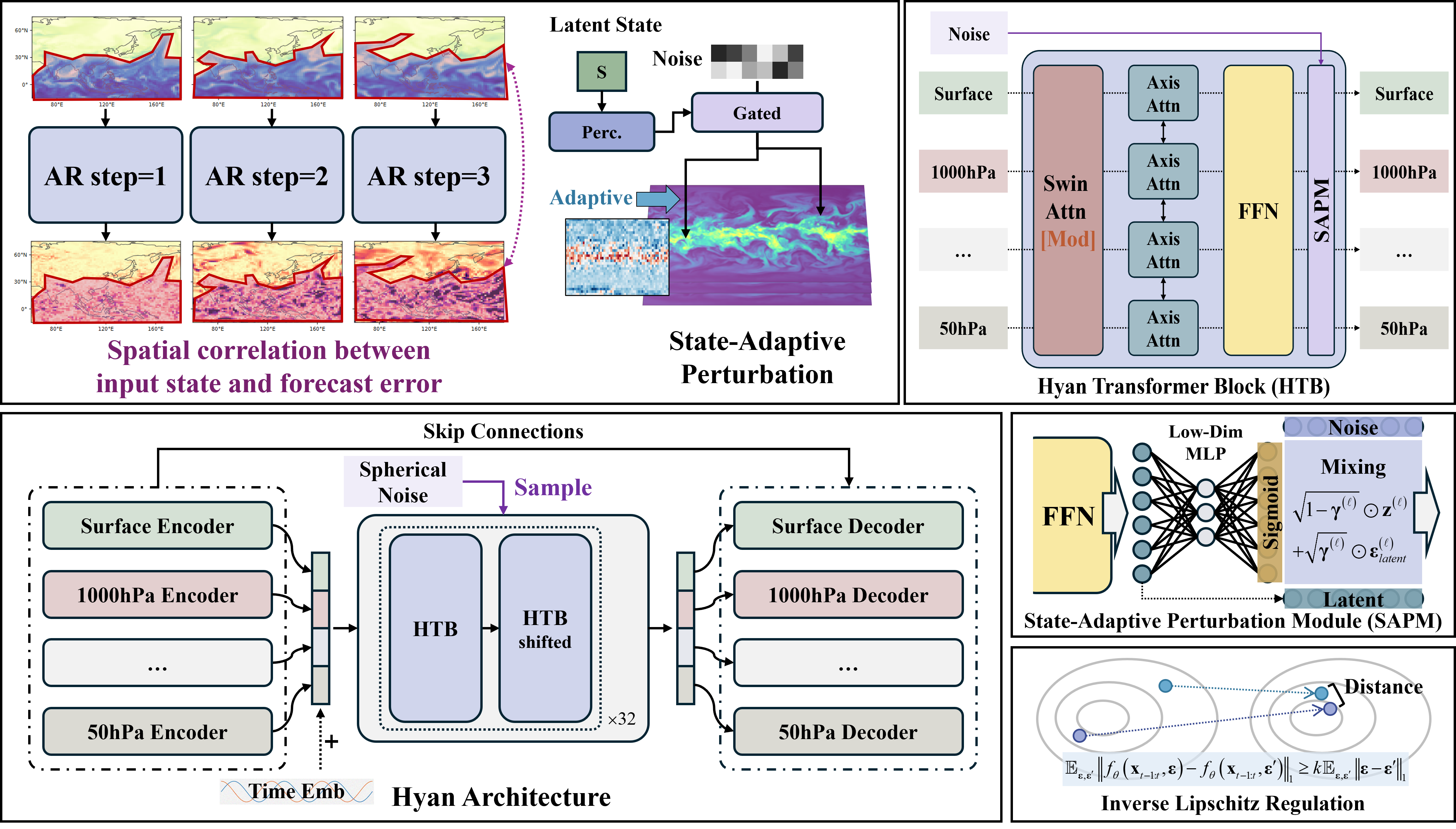}
    \caption{\textbf{Overview of the Hyan architecture.} Hyan introduces a state-adaptive perturbation paradigm, using a low-dimensional bottleneck MLP (Perc.) to extract latent information and guide adaptive perturbation injection. The backbone combines modified SwinV2 and AxisAttn modules, with separate encoders and decoders for 14 vertical levels and a shared 32-layer processor.}
    \label{fig:hyan_architecture}
\end{figure*}

\subsection{Noise-Conditioned Ensemble Forecasting}

We consider a stochastic forecasting model that maps the
input atmospheric states and an independent noise variable
to a next-state forecast. For an ensemble of $M$ members,
\begin{equation}
    \boldsymbol{\varepsilon}_{t+1}^{(m)}
    \overset{\mathrm{i.i.d.}}{\sim}
    \mathcal{N}(\mathbf{0}, \mathbf{I}_K),
    \qquad m = 1, \ldots, M,
    \label{eq:noise_sampling}
\end{equation}
where $K$ is the noise dimension. Each member is generated as
\begin{equation}
    \hat{\mathbf{x}}_{t+1}^{(m)}
    =
    f_{\theta}\!\left(
        \mathbf{x}_{t-1:t},
        \boldsymbol{\varepsilon}_{t+1}^{(m)}
    \right).
    \label{eq:noise_conditioned_forecast}
\end{equation}
The ensemble provides an empirical representation of the
model's predictive distribution, which aims to approximate
$p(\mathbf{x}_{t+1} \mid \mathbf{x}_{t-1:t})$.
For multistep forecasting, each member is advanced using its
own forecast history, with noise sampled independently at
each step.

An effective ensemble should represent conditional uncertainty
through meteorologically plausible and appropriately dispersed
forecasts. If, for a fixed input, the model output varies little
across noise realizations, the predictive distribution collapses
toward a deterministic forecast. We refer to this behavior as
\emph{conditional noise insensitivity}. This behavior is analogous
to latent-variable neglect associated with posterior collapse
in variational autoencoders~\citep{wang2021posterior}.

\section{Methodology}

Hyan combines a Transformer backbone with state-adaptive
noise injection to generate each ensemble member in a single
forward pass. We describe the backbone, perturbation module,
and training strategy below.

\subsection{Level-Wise Transformer Backbone}

As illustrated in Figure~\ref{fig:hyan_architecture}, the Hyan
backbone consists of level-specific encoders, a shared
latent-space processor, and level-specific decoders.
Atmospheric variables are organized into $V=14$ groups:
1 surface group and 13 pressure-level groups.
Each group is encoded separately, while the processor
exchanges information across groups through axial attention.
UNet-style skip connections link each encoder to its
corresponding decoder at multiple spatial scales.

Let $\mathbf{x}_{t-1:t}^{(v)}$ denote the input states for
group $v$ at two consecutive time steps. The backbone
computation is formulated as
\begin{align}
    \left(\mathbf{z}_{t}^{(v)}, \mathcal{F}_{t}^{(v)}\right)
    &=
    \mathcal{S}_{\phi_v}
    \left(\mathbf{x}_{t-1:t}^{(v)}\right),
    \label{eq:level_encoder}
    \\
    \mathbf{Z}_{t}
    &=
    \operatorname{Stack}_{v=1}^{V}
    \left(\mathbf{z}_{t}^{(v)}\right) + \mathbf{T}_{emb},
    \label{eq:level_stack}
    \\
    \hat{\mathbf{Z}}_{t+1}
    &=
    \mathcal{P}_{\theta}\left(\mathbf{Z}_{t}\right),
    \label{eq:latent_processor}
    \\
    \hat{\mathbf{x}}_{t+1}^{(v)}
    &=
    \mathcal{D}_{\psi_v}
    \left(
        \hat{\mathbf{z}}_{t+1}^{(v)},
        \mathcal{F}_{t}^{(v)}
    \right),
    \label{eq:level_decoder}
\end{align}
where $\mathcal{S}_{\phi_v}$ and $\mathcal{D}_{\psi_v}$ are
the group-specific encoder and decoder, respectively, and
$\mathcal{P}_{\theta}$ is the shared latent processor.
$\mathbf{z}_{t}^{(v)}$ and $\mathcal{F}_{t}^{(v)}$ denote
the latent representation and multiscale encoder features
of group $v$, respectively, and $\mathbf{T}_{\mathrm{emb}}$
is the temporal embedding inspired by~\citep{bodnar2025foundation}.

The encoders and decoders have separate parameters for each
group, allowing level-specific mappings between atmospheric
variables and latent features. The shared processor combines
spatial processing with axial attention along the level
dimension. The backbone uses Swin Transformer V2 blocks~\citep{liu2022swin} with SwiGLU
feed-forward networks~\citep{shazeer2020glu}, where a modified attention mask
keeps attention continuous in longitude so that the periodic 0°--360°
boundary is not treated as a seam.

\subsection{State-Adaptive Latent Perturbation}

\textbf{Spherical Noise Generation.}
Following GenCast~\citep{price2025gencast} and
FourCastNet~\citep{bonev2025fourcastnet}, we use spherical
harmonic noise to respect the geometry of the sphere.
We construct random noise fields on the sphere using a white
angular power spectrum truncated at degree 120, with equal
expected power across the retained spherical harmonic modes.
We sample 1 spherical noise field per level group on a
$120 \times 240$ grid and map it to the latent feature space.
Applying pixel unshuffle $n$ times rearranges spatial entries
into channels, yielding a noise tensor
$\boldsymbol{\varepsilon}$ of shape
\(
    \left(
        4^n V,\,
        120 / 2^n,\,
        240 / 2^n
    \right).
\)
A channel-wise linear projection followed by batch
normalization maps this tensor to the latent feature space:
\begin{equation}
    \boldsymbol{\varepsilon}_{\mathrm{latent}}
    =
    \operatorname{BatchNorm}
    \left(
        \mathbf{W}_{\mathrm{proj}}
        \boldsymbol{\varepsilon}
    \right),
    \label{eq:latent_noise_projection}
\end{equation}
where
$\mathbf{W}_{\mathrm{proj}}
\in \mathbb{R}^{D_{\mathrm{latent}} \times 4^n V}$
and $D_{\mathrm{latent}}$ is the latent channel dimension.

\textbf{State Conditioning via a Low-Dimensional Bottleneck.}
We use intermediate features to adapt the perturbation
strength to local atmospheric states and individual latent
channels. To achieve this with a modest parameter cost,
we use a bottleneck MLP that compresses the channel dimension
before projecting back to the original feature dimension.
At injection layer $\ell$, the mapping takes the latent
representation $\mathbf{z}^{(\ell)}$ as input and predicts
an element-wise mixing coefficient
$\boldsymbol{\gamma}^{(\ell)}$:
\begin{equation}
    \boldsymbol{\gamma}^{(\ell)}
    =
    \sigma\!\left(
        \mathbf{W}_{\mathrm{up}}^{(\ell)}
        \kappa\!\left(
            \mathbf{W}_{\mathrm{down}}^{(\ell)}
            \mathbf{z}^{(\ell)}
        \right)
    \right),
    \label{eq:state_aware_bottleneck}
\end{equation}
where
$\mathbf{W}_{\mathrm{down}}^{(\ell)}
\in \mathbb{R}^{r_\ell \times D_\ell}$,
$\mathbf{W}_{\mathrm{up}}^{(\ell)}
\in \mathbb{R}^{D_\ell \times r_\ell}$,
and $r_\ell = D_\ell/4$.
Here, $D_\ell$ is the feature dimension, $\kappa$ is the
SiLU activation used in the bottleneck MLP, and $\sigma$
is the sigmoid function. Bias terms are omitted for clarity.

The mapping is applied independently at each spatial
location with shared weights, allowing the mixing
coefficients to vary across both locations and latent
channels according to local atmospheric features.
The sigmoid constrains each coefficient to $(0,1)$.

\textbf{Adaptive Perturbation Injection.}
At layer $\ell$, let
$\boldsymbol{\varepsilon}_{\mathrm{latent}}^{(\ell)}$
denote the noise features with the same shape as
$\mathbf{z}^{(\ell)}$.
Inspired by the forward noising formulation of
DDPM~\citep{ho2020denoising}, we combine latent features
and noise using state-dependent mixing coefficients:
\begin{equation}
    \tilde{\mathbf{z}}^{(\ell)}
    =
    \sqrt{1-\boldsymbol{\gamma}^{(\ell)}}
    \odot
    \mathbf{z}^{(\ell)}
    +
    \sqrt{\boldsymbol{\gamma}^{(\ell)}}
    \odot
    \boldsymbol{\varepsilon}_{\mathrm{latent}}^{(\ell)},
    \label{eq:adaptive_perturbation_injection}
\end{equation}
where $\odot$ denotes element-wise multiplication and the
square roots are applied element-wise.
Unlike the prescribed noise schedule in DDPM,
$\boldsymbol{\gamma}^{(\ell)}$ is predicted from the
current latent features.

\subsection{Two-Stage Training}

Hyan is trained in two stages. We first pretrain the
deterministic backbone without perturbation modules, then
introduce the perturbation modules and fine-tune the model
with an ensemble objective and progressively longer
autoregressive rollouts.

\textbf{Stage 1: Deterministic Pretraining}

We pretrain the backbone using an area- and pressure-weighted
$L_1$ loss. For atmospheric fields $\mathbf{a}$ and
$\mathbf{b}$, define
\begin{equation}
    d_w(\mathbf{a},\mathbf{b})
    =
    \frac{1}{VHW}
    \sum_{v,h,w}
    \omega_h \omega_v
    \left\|
        \mathbf{a}(v,h,w)
        -
        \mathbf{b}(v,h,w)
    \right\|_1,
    \label{eq:weighted_distance}
\end{equation}
where the $L_1$ norm sums over the variables within
each level group, $\omega_h$ is the latitude-dependent
area weight, and $\omega_v$ is the level weight.
For pressure-level groups,
\begin{equation}
    \omega_v
    =
    \cos\left(
        \frac{1000-p_v}{1000}
        \frac{\pi}{2}
    \right),
    \label{eq:pressure_weight}
\end{equation}
where $p_v$ is the pressure in $\mathrm{hPa}$.
The surface-group weight and the normalization of
latitude weights are specified in the experimental setup.

The deterministic pretraining objective is
\begin{equation}
    \mathcal{L}_{\mathrm{det}}
    =
    d_w\left(
        \mathbf{x}_{t+1},
        f_{\theta}^{\mathrm{det}}
        \left(\mathbf{x}_{t-1:t}\right)
    \right),
    \label{eq:deterministic_loss}
\end{equation}
where $f_{\theta}^{\mathrm{det}}$ is the backbone without
perturbation modules.

\begin{figure*}[t]
\vspace{-0.5cm}
    \centering
    \includegraphics[width=1\textwidth]{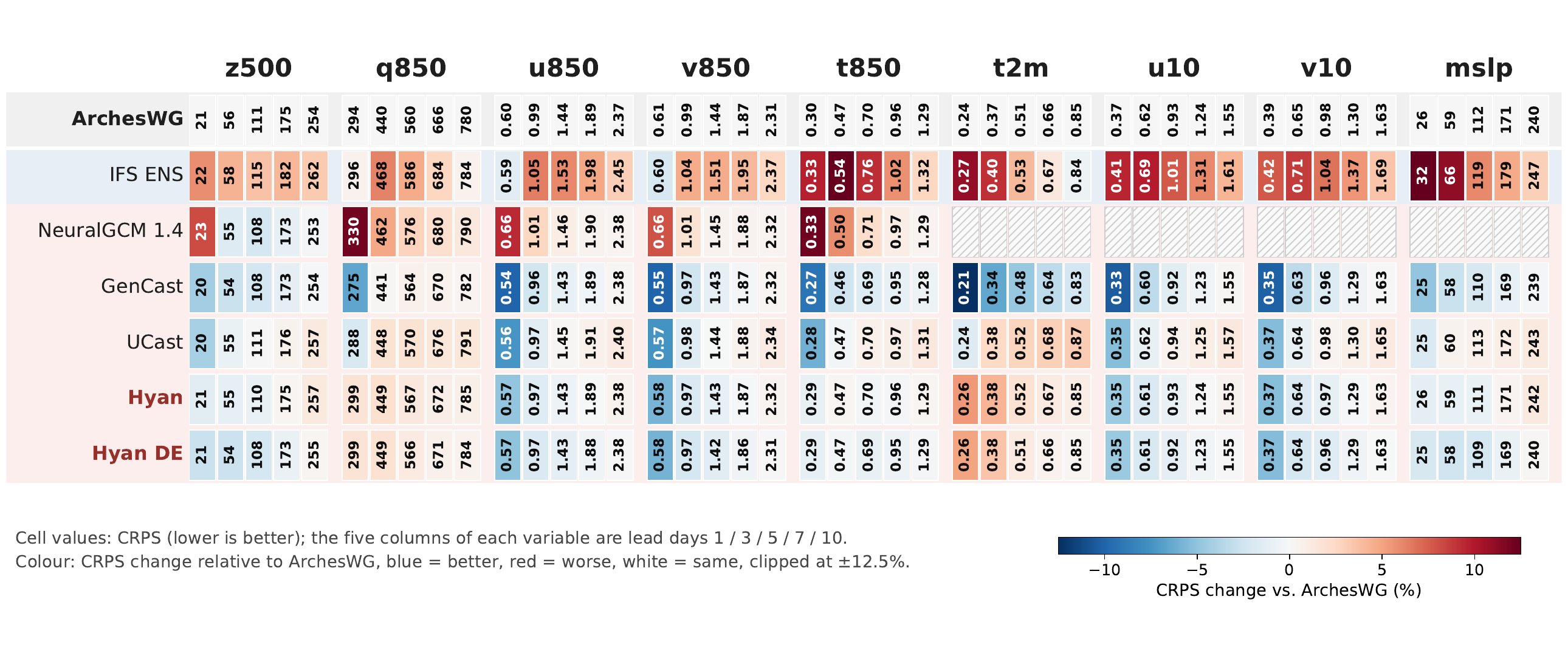}
    \vspace{-1cm}
    \caption{\textbf{WeatherBench2 CRPS.} This figure shows the 10-day CRPS
trajectories for 9 variables. Hyan and Hyan DE demonstrate
competitive probabilistic forecast skill relative to the baselines evaluated on the common 1.5° grid.}
    \label{fig:crps}
    \vspace{-0.5cm}
\end{figure*}

\textbf{Stage 2: Probabilistic Fine-Tuning}

We initialize the backbone from the pretrained model,
introduce the perturbation modules, and jointly fine-tune
the resulting stochastic model. Minimizing prediction
error alone can encourage the model to ignore the injected
noise. We therefore combine prediction error with pairwise
ensemble separation to counteract \textit{conditional noise
insensitivity}.

For a fixed input $\mathbf{h}=\mathbf{x}_{t-1:t}$ and target
$\mathbf{o}=\mathbf{x}_{t+1}$, let
$\mathbf{y}=f_{\theta}(\mathbf{h},\boldsymbol{\varepsilon})$
and
$\mathbf{y}'=f_{\theta}(\mathbf{h},\boldsymbol{\varepsilon}')$
be forecasts generated from independent noise samples.
We use the objective
\begin{equation}
    \mathcal{L}_{\alpha,\lambda}
    =
    \alpha\,
    \mathbb{E}\left[d_w(\mathbf{y},\mathbf{o})\right]
    -
    \lambda\,
    \mathbb{E}\left[d_w(\mathbf{y},\mathbf{y}')\right],
    \label{eq:probabilistic_objective}
\end{equation}
where $\alpha>0$ and $0<\lambda\leq\alpha/2$ balance
prediction error and ensemble separation.
The first term keeps forecasts close to the observation,
while the second counteracts contraction toward
noise-independent outputs.
This interpretation is motivated by the inverse-Lipschitz
perspective on preserving latent-dependent
variation~\citep{kinoshita2023controlling}: distinct noise
inputs should retain differences in the generated forecasts.
Our objective encourages such separation in expectation,
without enforcing a pointwise inverse-Lipschitz bound.

For $M\geq2$ independently sampled ensemble members,
the unbiased estimator is
\begin{equation}
    \begin{aligned}
        \widehat{\mathcal{L}}_{\alpha,\lambda}
        ={}&
        \frac{\alpha}{M}
        \sum_{m=1}^{M}
        d_w\left(\mathbf{y}^{(m)},\mathbf{o}\right)
        \\
        &-
        \frac{\lambda}{M(M-1)}
        \sum_{m\neq j}
        d_w\left(\mathbf{y}^{(m)},\mathbf{y}^{(j)}\right),
    \end{aligned}
    \label{eq:finite_ensemble_objective}
\end{equation}
where the second sum is over ordered pairs of distinct
members. The constraint $\alpha\geq2\lambda$ keeps the
objective nonnegative by the triangle inequality, preventing
the separation term from outweighing the prediction-error term.
At $\alpha=1$ and $\lambda=1/2$, the estimator is exactly
the weighted sum of componentwise fair CRPS
scores~\citep{ferro2014fair,leutbecher2019ensemble}.
Reducing $\lambda/\alpha$ weakens the separation term,
which may help mitigate overdispersion when the
spread--skill ratio (SSR) is too high.
Further details are provided in
Appendix~\ref{app:objective_derivation}.

Following a strategy similar to that of
\citet{keisler2022forecasting}, we progressively increase
the autoregressive forecast horizon during fine-tuning,
adding one step per training round over $R$ rounds.
Each ensemble member is advanced using its own forecast
history. We use truncated backpropagation through time
to limit the gradient propagation length.
The rollout schedule, multistep loss aggregation, and
truncation settings are specified in the experimental setup.

\section{Experiments}

\subsection{Experimental Settings}

\textbf{Datasets.}
We use the ERA5 reanalysis data distributed through
WeatherBench2~\citep{rasp2024weatherbench} at $1.5^\circ$
spatial resolution and 6-hour intervals. The data are split
into 1979--2018 for training, 2019 for validation, and 2020
for testing. Probabilistic fine-tuning uses the 2000--2018
subset of the training data. The complete list of atmospheric
variables and pressure levels is provided in
Appendix~\ref{app:data}. All input variables are standardized
before training.

\textbf{Baselines.}
We compare against strong ensemble forecasting baselines,
including GenCast at $0.25^\circ$, ArchesWeatherGen at
$1.5^\circ$, NeuralGCM at $1.4^\circ$,
UCast at $1.5^\circ$, and the operational NWP ensemble
model IFS ENS. All baselines are evaluated on a common
$1.5^\circ$ grid following the WeatherBench2 regridding
protocol. For UCast, we conduct evaluation using
the official code and pretrained weights. For the other
baselines, we use official results reported on WeatherBench2
rather than unofficial reproductions.
For a fairer comparison, we report IFS ENS scores verified
against its corresponding analysis. Detailed experimental
settings for Hyan are provided in Appendix~\ref{app:hyp}.

\textbf{Optimization.}
We use Muon~\citep{liu2025muon} for matrix-valued parameters
and AdamW for scalar- and vector-valued parameters.
During probabilistic fine-tuning, we set $\alpha=1$ and
$\lambda=1/2$. Starting from one forecast step, we increase
the autoregressive rollout length by one step every
1,500 training iterations, up to four steps.
Each forecast step spans 12 hours.
Additional optimization settings are reported in
Table~\ref{tab:optimization}.

\textbf{Ensemble Construction.}
For probabilistic fine-tuning, we use an ensemble size of
$M=3$. At evaluation time, Hyan generates $M=40$ ensemble
members. Hyan DE consists of 4 independently fine-tuned
Hyan instances, each generating 10 members with a different
random seed, resulting in a total ensemble size of $M=40$.

\textbf{Typhoon Evaluation.}
We evaluate Hyan and IFS ENS on 8 western North Pacific
typhoons in 2020 using 40-member track forecasts through
120 hours, verified against IBTrACS.
Evaluation details are provided in
Appendix~\ref{app:typhoon_setup}.

\subsection{WeatherBench2 1.5$^\circ$ Evaluation}

We evaluate Hyan and Hyan DE on key WeatherBench2 variables
using 10-day forecasts initialized at 00:00 and 12:00 UTC
throughout 2020. Representative results appear in
Figs.~\ref{fig:crps}, \ref{fig:rmse}, and \ref{fig:ssr},
with complete results in Appendix~\ref{app:cr}.

As shown in Fig.~\ref{fig:crps}, Hyan and Hyan DE achieve
competitive probabilistic forecast skill across most variables
and lead times. Over the first five forecast days, Hyan DE
reduces mean CRPS by 8.22\% relative to IFS ENS and by 1.23\%
relative to ArchesWeatherGen, a strong baseline at the same
$1.5^\circ$ resolution. At 24 hours, Hyan DE reduces CRPS
relative to ArchesWeatherGen by approximately 2--3\% for
MSLP and Z500 and 5--6\% for wind components at 850~hPa
and 10~m. T850 improves by approximately 1\%, while Q850
and T2M show higher CRPS. Beyond five days, both Hyan
variants remain competitive with GenCast despite its finer
$0.25^\circ$ resolution.

\begin{table}[t]
\renewcommand{\arraystretch}{1.0}
\centering
\caption{Mean member track errors (km) over 8 typhoons in 2020.
Values are mean $\pm$ inter-storm standard deviation with equal storm
weights.}
\vspace{-0.2cm}
\label{tab:eight-storm-member-track-error}
\small
\setlength{\tabcolsep}{3pt}
\begin{tabular}{l*{5}{c}}
\toprule
Lead time (h) & 24 & 48 & 72 & 96 & 120 \\
\midrule
Ours & $\mathbf{60.1 \pm 29.2}$ & $\mathbf{91.7 \pm 29.3}$ & $\mathbf{159.9 \pm 49.1}$ & $\mathbf{261.3 \pm 94.0}$ & $\mathbf{379.5 \pm 105.0}$ \\
IFS ENS & $85.9 \pm 41.1$ & $144.5 \pm 37.6$ & $227.0 \pm 87.8$ & $323.7 \pm 180.1$ & $623.3 \pm 403.2$ \\
\bottomrule
\end{tabular}
\vspace{-0.4cm}
\end{table}

\begin{figure*}[t]
    \centering
    \includegraphics[width=0.75\textwidth]{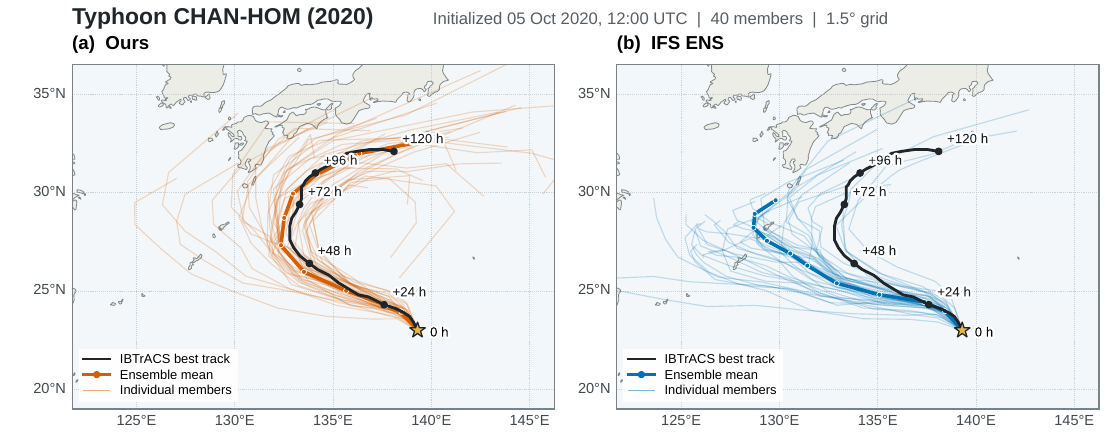}
    \vspace{-0.2cm}
    \caption{\textbf{Typhoon CHAN-HOM (2020) track forecasts.}
Hyan and IFS ENS ensemble forecasts compared with the
IBTrACS best track.}
\vspace{-0.8cm}
    \label{fig:chan-hom}
    
\end{figure*}

Figures~\ref{fig:rmse} and \ref{fig:crps} show that Hyan DE
provides modest improvements in ensemble-mean RMSE and
CRPS over Hyan. As shown in Fig.~\ref{fig:ssr}, deep
ensembling brings SSR closer to 1 when Hyan is
underdispersive, but can introduce slight overdispersion
when its spread is already appropriate. These results
suggest that further gains from deep ensembling are
limited when the base model's SSR is close to 1.

\subsection{Tropical Cyclone Tracks}

As shown in Table~\ref{tab:eight-storm-member-track-error} and
Fig.~\ref{fig:chan-hom}, Hyan achieves lower mean member
track errors than IFS ENS at all evaluated lead times.
Errors decrease from 85.9 to 60.1~km at 24 hours and from
227.0 to 159.9~km at 72 hours, corresponding to reductions
of approximately 30\%. The CHAN-HOM case illustrates
closer agreement with the observed track, particularly
during the later northward turn.

\section{Ablation Study}
\subsection{Perturbation Modules}

\begin{table}[t]
    \centering
    \caption{\textbf{Ablation of perturbation modules within Hyan.}
    Results are averaged over the first five forecast days.
    \textbf{Perf. change} measures the relative change in CRPS gain
    over IFS ENS compared with full Hyan.}
    \label{tab:ablation}
    \small
    \setlength{\tabcolsep}{4pt}
    \renewcommand{\arraystretch}{1.0}
\vspace{-0.2cm}
    \begin{tabular}{llccccc}
        \toprule
        \multirow{2}{*}{\textbf{Configuration}} &
        \multirow{2}{*}{\textbf{Metric}} &
        \multicolumn{4}{c}{\textbf{Variables}} &
        \multirow{2}{*}{\textbf{Average}} \\
        \cmidrule(lr){3-6}
        & & \textbf{$t2m$} & \textbf{$z500$}
        & \textbf{$q850$} & \textbf{$u850$} & \\
        \midrule

        \multirow{3}{*}{Global AdaLN}
        & CRPS
        & 0.4041 & 67.18 & 459.88 & 1.0434
        & \multirow{2}{*}{--} \\
        & SSR
        & 0.9399 & 1.2140 & 0.9214 & 0.9932 & \\
        & Perf. change
        & \cellcolor{red!15}{-127.21\%}
        & \cellcolor{red!15}{-194.61\%}
        & \cellcolor{red!15}{-135.29\%}
        & \cellcolor{red!15}{-79.50\%}
        & \cellcolor{red!15}{-134.15\%} \\
        \midrule

        \multirow{3}{*}{Feature Dropout}
        & CRPS
        & 0.3853 & 60.49 & 443.66 & 0.9875
        & \multirow{2}{*}{--} \\
        & SSR
        & 0.8535 & 1.0393 & 0.8877 & 0.9751 & \\
        & Perf. change
        & \cellcolor{blue!12}{+0.68\%}
        & \cellcolor{red!15}{-23.07\%}
        & \cellcolor{red!15}{-8.37\%}
        & \cellcolor{blue!12}{+1.15\%}
        & \cellcolor{red!15}{-7.40\%} \\
        \midrule

        \multirow{3}{*}{Static Gate}
        & CRPS
        & 0.3869 & 59.58 & 445.58 & 0.9882
        & \multirow{2}{*}{--} \\
        & SSR
        & 0.8018 & 0.9788 & 0.8624 & 0.9296 & \\
        & Perf. change
        & \cellcolor{red!15}{-10.20\%}
        & \cellcolor{blue!12}{+0.25\%}
        & \cellcolor{red!15}{-23.39\%}
        & \cellcolor{blue!12}{+0.14\%}
        & \cellcolor{red!15}{-8.29\%} \\
        \midrule

        \multirow{2}{*}{\shortstack[l]{\textbf{Hyan}\\
        \textbf{(State-Adaptive Gate)}}}
        & CRPS
        & 0.3854 & 59.59 & 442.59 & 0.9883
        & \multirow{2}{*}{--} \\
        & SSR
        & 0.8778 & 1.0526 & 0.9130 & 0.9845 & \\
        \bottomrule
    \end{tabular}
    \vspace{-0.3cm}
\end{table}

We evaluate the proposed state-adaptive perturbation mechanism
by replacing the perturbation module within Hyan.
All variants retain the same perturbation locations and
remaining network architecture, start from the same pretrained
checkpoint, and undergo the same autoregressive fine-tuning
procedure. Evaluation uses $M=10$ ensemble members for all variants.

We consider four perturbation configurations:
\begin{itemize}
    \item \textbf{Global AdaLN (86.43M)}: spatially shared, noise-driven
    modulation using adaptive layer normalization, following
    \citet{alet2025skillful}.

    \item \textbf{Feature Dropout (86.10M)}: stochastic masking of latent
    features with a fixed dropout probability~\citep{cachay2026u}.

    \item \textbf{Static Gate (86.12M + 13.99M)}: learned but state-independent
    perturbation mixing. We remove the state-dependent bottleneck
    mapping and retain only a learnable bias, followed by the
    same sigmoid transformation as in Hyan.

    \item \textbf{State-Adaptive Gate (86.45M + 13.99M)}: the proposed
    module, which predicts spatially varying perturbation mixing
    coefficients from local latent features.
\end{itemize}

All variants have the same number of learnable parameters
for feature extraction, approximately 86M.
The \textbf{Static Gate} and \textbf{State-Adaptive Gate} variants include
approximately 14M additional parameters to map the
14-dimensional noise to the model's feature dimension.
These parameters are used solely for noise projection
and do not affect the network's feature-extraction capacity.

Table~\ref{tab:ablation} compares mean CRPS and SSR over
the first five forecast days. Global AdaLN has the highest
CRPS across all evaluated variables, suggesting limitations
of globally shared modulation in representing spatially
varying uncertainty. Feature Dropout performs substantially
better but remains less competitive than Hyan on average,
with a 23.07\% degradation for $z500$.
Static Gate performs comparably to Dropout, retaining
learnable global perturbation strengths and spatially
varying noise but losing state conditioning. Its average
performance drops by 8.29\% relative to Hyan, and its SSR
is lower across all variables. Together, these results
support conditioning perturbation strength on local latent
features to improve probabilistic skill and ensemble dispersion.

\subsection{Mixing Methods}

We ablate the adaptive mixing mechanism by comparing
latent-side adaptation, noise-side adaptation, and our
two-sided formulation. For a controlled comparison,
we replace each ablated coefficient with $2/3$, the
expected value of $\sqrt{\gamma}$ when
$\gamma\sim\mathcal{U}(0,1)$, rather than simply removing it.
As shown in Table~\ref{tab:mixing_ablation}, latent-side
adaptation performs better than noise-side adaptation,
with average reductions in CRPS gain of 5.35\% and
11.96\%, respectively, relative to full Hyan.
Two-sided adaptation performs best overall, suggesting
that jointly adjusting the latent contribution and
noise amplitude provides a more effective balance
between state preservation and stochastic perturbation.

\section{Visualization Analysis}

\begin{figure*}[t]
    \centering
    \includegraphics[width=0.8\textwidth]{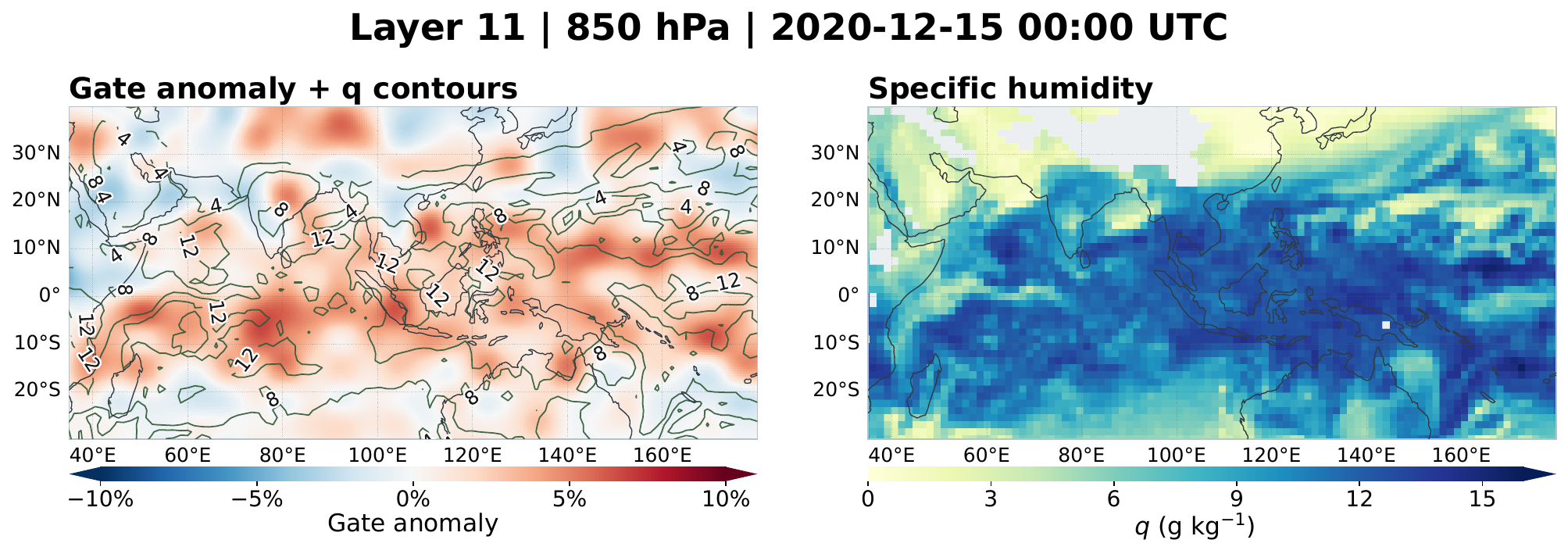}
    \vspace{-0.2cm}
    \caption{\textbf{Noise mixing coefficient and specific humidity.}
Spatial distributions of perturbation intensity $\sqrt{\gamma}$
(shown as anomalies, left) and specific humidity $q$ (right)
at 850~hPa.}
    \label{fig:vis}
    \vspace{-0.5cm}
\end{figure*}

As shown in Fig.~\ref{fig:vis}, the learned
perturbation intensity $\sqrt{\gamma}$ exhibits spatial patterns
that show some correspondence with those of physical
atmospheric variables, suggesting that the perturbations
reflect aspects of the underlying atmospheric state.
Additional results are provided in Appendix~\ref{fig:more_gate}.

\begin{table}[t]
    \centering
    \caption{\textbf{Coefficient ablation of the perturbation modules in Hyan.}
Results are averaged over the first five forecast days.}
    \label{tab:mixing_ablation}
    \small
    \setlength{\tabcolsep}{4pt}
    \renewcommand{\arraystretch}{1.0}
    \vspace{-0.2cm}
    \begin{tabular}{llccccc}
        \toprule
        \multirow{2}{*}{\textbf{Configuration}} &
        \multirow{2}{*}{\textbf{Metric}} &
        \multicolumn{4}{c}{\textbf{Variables}} &
        \multirow{2}{*}{\textbf{Average}} \\
        \cmidrule(lr){3-6}
        & & \textbf{$t2m$} & \textbf{$z500$}
        & \textbf{$q850$} & \textbf{$u850$} & \\
        \midrule

        \multirow{3}{*}{$2/3\cdot
    
    \mathbf{z}
    +
    \sqrt{\boldsymbol{\gamma}}
    \odot
    \boldsymbol{\varepsilon}$}
        & CRPS
        & 0.3856 & 61.45 & 442.20 & 0.9896
        & \multirow{2}{*}{--} \\
        & SSR
        & 0.8813 & 1.0422 & 0.9089 & 0.9867 & \\
        & Perf. change
        & \cellcolor{red!15}{-1.35\%}
        & \cellcolor{red!15}{-47.69\%}
        & \cellcolor{blue!12}{+3.05\%}
        & \cellcolor{red!15}{-1.87\%}
        & \cellcolor{red!15}{-11.96\%} \\
        \midrule

        \multirow{3}{*}{$\sqrt{1-\boldsymbol{\gamma}}
    \odot
    \mathbf{z}
    +
    2/3\cdot
    \boldsymbol{\varepsilon}$}
        & CRPS
        & 0.3865 & 60.35 & 441.96 & 0.9879
        & \multirow{2}{*}{--} \\
        & SSR
        & 0.8768 & 1.0451 & 0.9071 & 0.9816 & \\
        & Perf. change
        & \cellcolor{red!15}{-7.43\%}
        & \cellcolor{red!15}{-19.48\%}
        & \cellcolor{blue!12}{+4.93\%}
        & \cellcolor{blue!12}{+0.57\%}
        & \cellcolor{red!15}{-5.35\%} \\
        \midrule

        \multirow{2}{*}{\shortstack[l]{\textbf{Hyan}}}
        & CRPS
        & 0.3854 & 59.59 & 442.59 & 0.9883
        & \multirow{2}{*}{--} \\
        & SSR
        & 0.8778 & 1.0526 & 0.9130 & 0.9845 & \\
        \bottomrule
    \end{tabular}
\end{table}

\section{Conclusion}

We presented Hyan, an efficient ensemble weather forecasting model
that generates stochastic forecasts through state-adaptive
perturbations of intermediate representations. A lightweight
bottleneck network predicts mixing coefficients from local latent
features, enabling spatially varying perturbations conditioned on
 the atmospheric state. Hyan generates each ensemble member with a
single forward pass per forecast step, avoiding iterative diffusion
sampling. On WeatherBench2 at $1.5^\circ$ resolution, its
deep-ensemble variant, Hyan DE, reduces CRPS by an average of 8.22\%
relative to IFS ENS over the first five forecast days and achieves
performance competitive with ArchesWeatherGen at only 10.51\% of its
inference cost. Ablation experiments support the benefits of state
conditioning, while visualizations show that perturbation intensity
exhibits distinct spatial patterns across initialization times,
with some correspondence to the underlying atmospheric state.
Typhoon track experiments further demonstrate Hyan's generalization
to extreme weather conditions.

\section*{AI Use Statement}
Large language models (LLMs) were used to assist with writing
utility scripts for plotting and statistical analysis, and to
refine the wording of the manuscript. They were not used to
modify the core model implementation or generate any figures.
All research questions, methodological choices, experimental
decisions, results, and conclusions were determined and reviewed
by the authors, who take full responsibility for the content of
this paper.


\bibliography{iclr2027_conference}
\bibliographystyle{iclr2027_conference}

\appendix
\newpage
\section*{Appendix}
\section{Dataset Details}
\label{app:data}

Table~\ref{tab:data_variables} summarizes the variables used by
Hyan. The model takes atmospheric and single-level variables as
inputs and predicts their corresponding future states. The
atmospheric variables include geopotential, specific humidity,
zonal and meridional wind components, temperature, and vertical
velocity. These variables are provided at the 13 standard pressure
levels used in WeatherBench2~\citep{rasp2024weatherbench}, namely
50, 100, 150, 200, 250, 300, 400, 500, 600, 700, 850, 925, and
1000~$\mathrm{hPa}$. The single-level variables include 2-metre
temperature, 10-metre zonal and meridional wind components, and
mean sea-level pressure. The model also receives temporal
information and static geographical fields, including time,
surface geopotential, and the land--sea mask. These auxiliary
variables are used as inputs but are not predicted.

\begin{table*}[h]
    \centering
    \caption{\textbf{Description of data variables used.}
    The table summarizes the meteorological variables included in this study,
    together with their corresponding names and vertical levels.}
        
    \label{tab:data_variables}
    \begin{tabular}{llll}
        \toprule
        \textbf{Type} &
        \textbf{Variable name} &
        \textbf{Short name} &
        \textbf{Role} \\
        \midrule

        Atmospheric &
        geopotential &
        $z$ &
        Input/Predicted \\

        Atmospheric &
        specific humidity &
        $q$ &
        Input/Predicted \\

        Atmospheric &
        u component of wind &
        $u$ &
        Input/Predicted \\

        Atmospheric &
        v component of wind &
        $v$ &
        Input/Predicted \\

        Atmospheric &
        temperature &
        $t$ &
        Input/Predicted \\

        Atmospheric &
        vertical velocity &
        $w$ &
        Input/Predicted \\

        Single &
        2 metre temperature &
        $2t$ &
        Input/Predicted \\

        Single &
        10 metre u wind component &
        $10u$ &
        Input/Predicted \\

        Single &
        10 metre v wind component &
        $10v$ &
        Input/Predicted \\

        Single &
        mean sea level pressure &
        $\mathrm{msl}$ &
        Input/Predicted \\

        \midrule

        Clock &
        time &
        N/A &
        Input \\

        Static &
        geopotential at surface &
        $z_s$ &
        Input \\

        Static &
        land--sea mask &
        $\mathrm{lsm}$ &
        Input \\

        \bottomrule
    \end{tabular}
\end{table*}

\section{Typhoon Evaluation Setup}
\label{app:typhoon_setup}

We evaluate eight western North Pacific typhoons in 2020:
VONGFONG, KUJIRA, BAVI, MAYSAK, CHAN-HOM, MOLAVE, GONI,
and SAUDEL. For each storm, we select 1 initialization
approximately 48 hours before peak intensity.
Hyan and IFS ENS each use 40 ensemble members, evaluated
on a common $1.5^\circ$ grid at 12-hour intervals through
120 hours. IFS ENS data are obtained from WeatherBench2.
Both models use the same sea-level-pressure-based tracking
algorithm, initialized at the observed storm center,
with each member tracked independently.
IBTrACS best tracks provide the verification reference.
Member track errors are measured as great-circle distances
between forecast and observed centers.
We retain paired verification times with observed winds
of at least 34~kt and at least 20 successfully tracked
members from each model. At each lead time, errors are
first averaged over valid members within each storm,
then equally across storms.

\section{Detailed Settings}
\label{app:hyp}
\begin{figure*}[h]
    \centering
    \includegraphics[width=.85\textwidth]{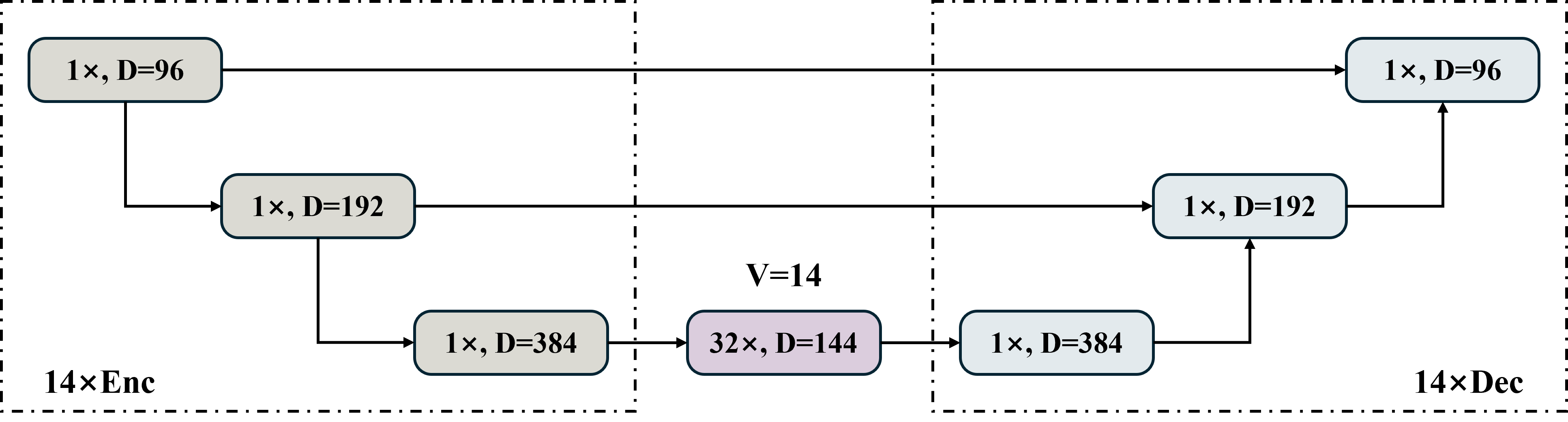}
    \caption{\textbf{Hyan architectural hyperparameters.}
The diagram summarizes the number of layers and latent dimensions
of the main network components.}
    \label{fig:hyperparameters}
\end{figure*}

\textbf{Model Architecture.}
The detailed architectural hyperparameters of the Hyan backbone,
including its feature dimensions and number of layers, are
summarized in Fig.~\ref{fig:hyperparameters}.

\begin{table}[t]
    \centering
    \caption{\textbf{Optimization settings.}
   The table summarizes the training hyperparameters used during
   pretraining and fine-tuning.}
    \label{tab:optimization}
    \begin{tabular}{lcc}
        \toprule
        \textbf{Configuration} &
        \textbf{Pretraining} &
        \textbf{Fine-tuning} \\
        \midrule
        Optimizer for 1D parameters & AdamW & AdamW \\
        Optimizer for 2D parameters & Muon & Muon \\
        Learning rate & $1\times10^{-4}$ & $5\times10^{-5}$ \\
        Weight decay for 1D parameters & $1\times10^{-5}$ & $1\times10^{-5}$ \\
        Weight decay for 2D parameters & $1\times10^{-5}$ & $1\times10^{-3}$ \\
        Batch size & 4 & 2 \\
        Optimization steps & 200,000 & 8,000 \\
        \bottomrule
    \end{tabular}
\end{table}

\section{Training and Inference Budgets}

To compare computational costs across models and hardware
platforms, we express inference costs in A100-equivalent
seconds and training costs in A100-equivalent GPU-days.
Following the evaluation methodology of
\citet{cachay2026u,couairon2026archesweathergen}, we use
their reported computational budgets together with our
local measurements:

\begin{itemize}
    \item[$\bullet$] \textbf{ArchesWeatherGen:}
    Training requires approximately 45 V100 GPU-days. The
    inference time is approximately 3.5 seconds per forecast
    step on an A100 GPU.

    \item[$\bullet$] \textbf{NeuralGCM:}
    Training takes approximately 10 days on 128 TPU v5e devices.
    A 10-day forecast requires approximately 12.4 seconds on a
    single TPU v4 device.

    \item[$\bullet$] \textbf{GenCast:}
    Pretraining requires approximately 112 TPU v5-days, while
    fine-tuning requires approximately 48 TPU v5-days. A
    15-day forecast takes approximately 8 minutes on a single
    device.

    \item[$\bullet$] \textbf{UCast:}
    Training requires approximately 8.2 H200 GPU-days,
    or 11.8 H200 GPU-days for the deep-ensemble variant.
    We measure its inference time directly: with FP32 and
    \texttt{torch.compile}, one forecast step takes
    approximately 218~ms on a single A100 GPU, after
    compilation and warm-up and averaged over repeated runs.

    \item[$\bullet$] \textbf{Hyan:}
    Training takes approximately 4 days, followed by 1 day
    of fine-tuning, on 2 NVIDIA RTX PRO 6000 GPUs.
    Following the same protocol, inference takes approximately
    369~ms per forecast step on a single A100 GPU with FP32
    and \texttt{torch.compile}, and approximately 157.3~ms
    per forecast step on a single RTX PRO 6000 GPU.

\end{itemize}

For hardware normalization, we adopt the conversion factors
reported in \citet{couairon2026archesweathergen,cachay2026u}
for V100, H200, and TPU devices:
\[
    2\,\mathrm{V100}
    \approx
    1\,\mathrm{A100},
    \qquad
    1\,\mathrm{TPU\ v4}
    \approx
    1.5\,\mathrm{A100},
    \qquad
    1\,\mathrm{H200}
    \approx
    2.5\,\mathrm{A100},
\]
\[
    1\,\mathrm{TPU\ v5/v5e}
    \approx
    3\,\mathrm{A100}.
\]

The remaining quantities are the training runs on RTX PRO 6000
GPUs, for which no reference factor is available. Since our own
model is the only one we run on both devices under an identical
protocol, we anchor the conversion on it: one forecast step
takes approximately 157.3~ms on a single RTX PRO 6000 and
approximately 369~ms on a single A100, both in FP32 with
\texttt{torch.compile}. This gives an empirical ratio of about
2.4, which we deliberately round up and use as
\[
    1\,\mathrm{RTX\ PRO\ 6000}
    \approx
    3\,\mathrm{A100}.
\]

Using these factors, we convert all runtimes into
A100-equivalent seconds per ensemble member and per forecast
step. The resulting normalized costs are reported in
Fig.~\ref{fig:radar}.

\section{Analysis of the Training Objective}
\label{app:objective_derivation}

Fix an input $\mathbf{h}$ and target $\mathbf{o}$.
Let $\mathbf{y}$ and $\mathbf{y}'$ be independent draws
from the predictive distribution conditioned on $\mathbf{h}$.
Assume finite expected weighted absolute error and define
\[
    A=\mathbb{E}[d_w(\mathbf{y},\mathbf{o})],
    \qquad
    B=\mathbb{E}[d_w(\mathbf{y},\mathbf{y}')].
\]
The population objective is
$\mathcal{L}_{\alpha,\lambda}=\alpha A-\lambda B$,
with $\alpha,\lambda>0$.

\textbf{Nonnegativity.}
The triangle inequality gives
\[
    d_w(\mathbf{y},\mathbf{y}')
    \leq
    d_w(\mathbf{y},\mathbf{o})
    +
    d_w(\mathbf{y}',\mathbf{o}),
\]
and hence $B\leq2A$. Therefore,
\begin{equation}
    \mathcal{L}_{\alpha,\lambda}
    \geq
    (\alpha-2\lambda)A
    \geq0
    \qquad\text{if }\alpha\geq2\lambda.
    \label{eq:app_population_bound}
\end{equation}

For any $M\geq2$ ensemble members, summing the same
inequality over ordered pairs yields
\[
    \sum_{m\neq j}
    d_w(\mathbf{y}^{(m)},\mathbf{y}^{(j)})
    \leq
    2(M-1)\sum_{m=1}^{M}
    d_w(\mathbf{y}^{(m)},\mathbf{o}).
\]
Substituting into Eq.~\ref{eq:finite_ensemble_objective}
gives
\begin{equation}
    \widehat{\mathcal{L}}_{\alpha,\lambda}
    \geq
    \frac{\alpha-2\lambda}{M}
    \sum_{m=1}^{M}
    d_w(\mathbf{y}^{(m)},\mathbf{o})
    \geq0
    \qquad\text{if }\alpha\geq2\lambda.
    \label{eq:app_finite_bound}
\end{equation}
Thus, the separation term cannot outweigh the
prediction-error term under this coefficient constraint.

\textbf{Unbiased estimation.}
For conditionally i.i.d.\ ensemble members, each
prediction-error term has expectation $A$, and each
off-diagonal pairwise distance has expectation $B$.
Consequently, for any $M\geq2$,
\begin{equation}
    \mathbb{E}
    \left[\widehat{\mathcal{L}}_{\alpha,\lambda}\right]
    =
    \alpha A-\lambda B
    =
    \mathcal{L}_{\alpha,\lambda}.
    \label{eq:app_unbiased_objective}
\end{equation}

\textbf{Connection to fair CRPS.}
Write
\[
    d_w(\mathbf{a},\mathbf{b})
    =
    \sum_c w_c|a_c-b_c|,
    \qquad w_c\geq0,
\]
where $c$ indexes scalar components and $w_c$ includes
the weights and normalization in
Eq.~\ref{eq:weighted_distance}.
The componentwise fair CRPS estimator is
\begin{equation}
    \begin{aligned}
        \widehat{\operatorname{CRPS}}_{\mathrm{fair},c}
        ={}&
        \frac{1}{M}\sum_{m=1}^{M}
        |y_c^{(m)}-o_c|
        \\
        &-
        \frac{1}{2M(M-1)}
        \sum_{m\neq j}
        |y_c^{(m)}-y_c^{(j)}|.
    \end{aligned}
    \label{eq:app_fair_crps}
\end{equation}
Substitution gives the decomposition
\begin{equation}
    \begin{aligned}
        \widehat{\mathcal{L}}_{\alpha,\lambda}
        ={}&
        2\lambda\sum_c w_c
        \widehat{\operatorname{CRPS}}_{\mathrm{fair},c}
        \\
        &+
        \frac{\alpha-2\lambda}{M}
        \sum_{m=1}^{M}
        d_w(\mathbf{y}^{(m)},\mathbf{o}).
    \end{aligned}
    \label{eq:app_crps_connection}
\end{equation}
When $\alpha=2\lambda$, the objective is a positively
scaled weighted sum of componentwise fair CRPS scores,
with exact equality at $\alpha=1$ and $\lambda=1/2$.
Reducing $\lambda/\alpha$ below $1/2$ introduces an
additional prediction-error penalty relative to fair
CRPS, weakening the incentive for ensemble separation.
Whether this improves SSR requires empirical assessment.

\begin{figure*}[hp]
\section{Complete Results on WeatherBench2}
\label{app:cr}
    \centering
    \includegraphics[width=0.9\textwidth]{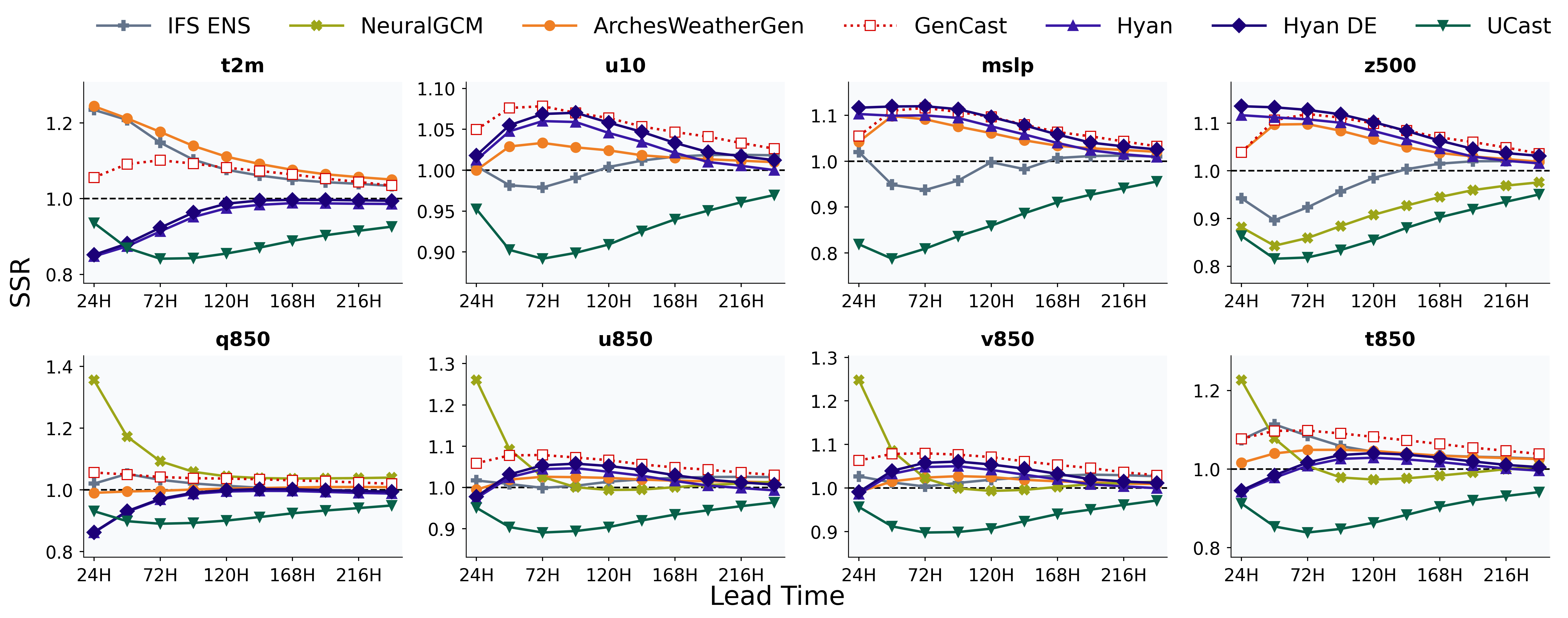}
    \caption{\textbf{WeatherBench2 SSR.} This figure compares the SSR of different models on the test set. Except for \(t2m\) and \(q850\), Hyan and Hyan DE generally achieve competitive spread–error consistency. Hyan DE produces higher SSR values than Hyan across all variables.}
    \label{fig:ssr}
    \vspace{-0.5cm}
\end{figure*}

\begin{figure*}[p]
    \centering
    \includegraphics[width=\textwidth]{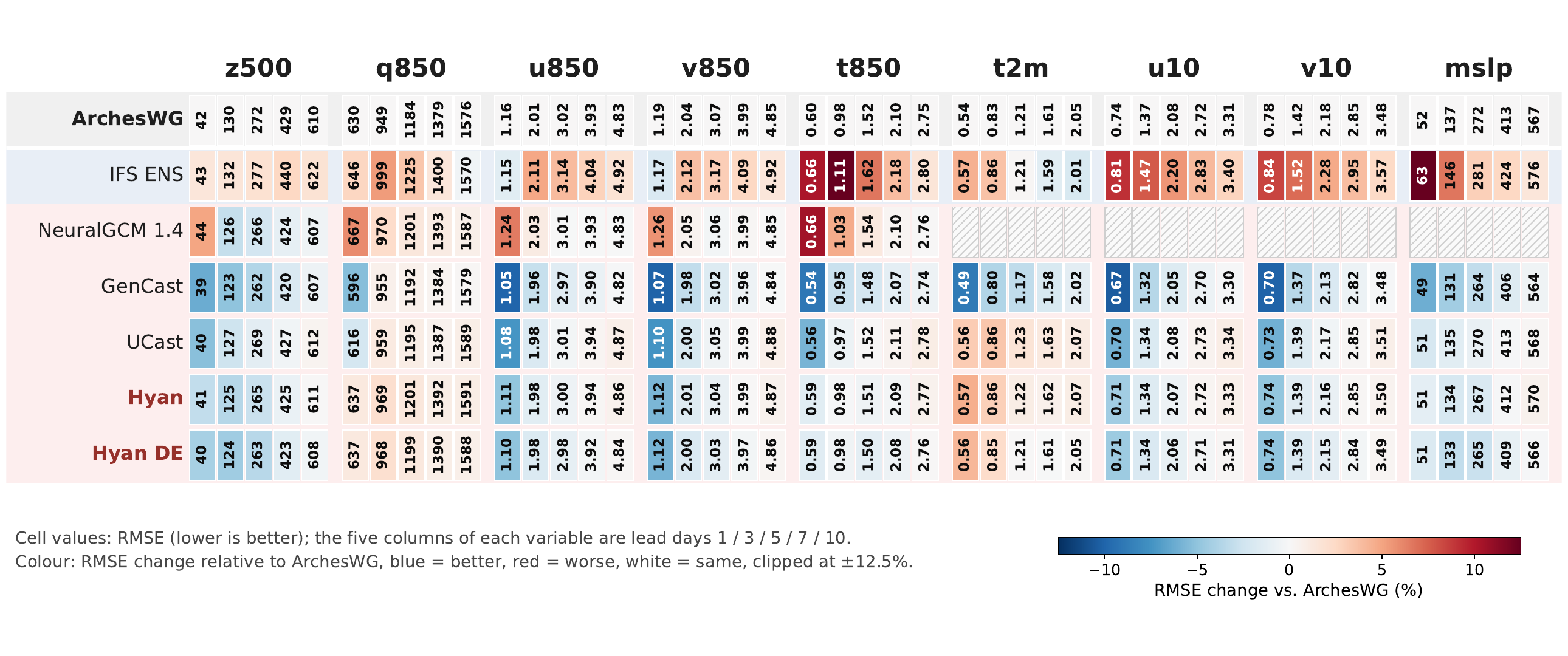}
    \caption{\textbf{WeatherBench2 RMSE.} Similar to the CRPS results, Hyan DE achieves competitive results over the other baselines across the 9 variables and the 10-day forecast horizon.}
    \label{fig:rmse}
    \vspace{-0.5cm}
\end{figure*}

\begin{figure*}[p]
    \centering
    \includegraphics[width=0.9\textwidth]{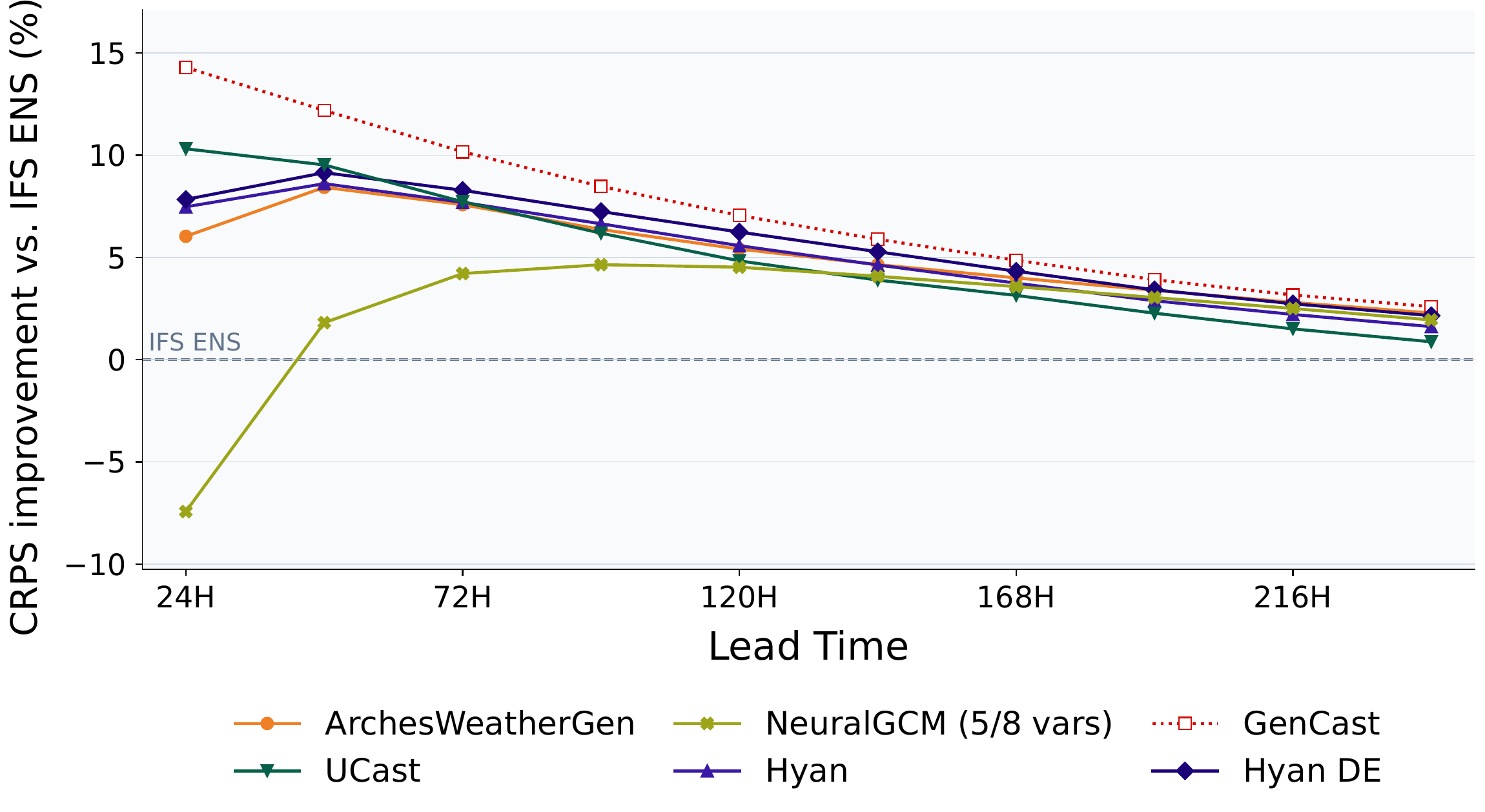}
    \caption{\textbf{Mean CRPS improvement over IFS ENS.}
Percentage improvement (positive is better) as a function of lead time from
24 to 240~h, averaged over the evaluated variables; Hyan remains above the
IFS ENS reference at all lead times.}
    \label{fig:ssr_mean}
    \vspace{-0.5cm}
\end{figure*}

\newcommand{\WeatherModelRow}[1]{%
    & #1
    & -- & -- & -- 
    & -- & -- & -- 
    & -- & -- & -- 
    & -- & -- & -- 
    & -- & -- & -- 
    & -- & -- & -- 
    & -- & -- & -- 
    & -- & -- & -- 
    & -- & -- & -- 
    & -- & -- & -- 
    \\
}

\newcommand{\WeatherVariableBlock}[1]{%
    \multirow{6}{*}{#1}
    \WeatherModelRow{IFS ENS}
    \WeatherModelRow{ArchesWG}
    \WeatherModelRow{NeuralGCM}
    \WeatherModelRow{GenCast}
    \WeatherModelRow{Hyan}
    \WeatherModelRow{Hyan DE}
}

\begin{sidewaystable*}[p]
    \centering
    \caption{\textbf{Complete results on WeatherBench2 (1/2).}
500\,hPa geopotential, and 850\,hPa specific humidity, wind and temperature.
Forecast performance is reported at all 10 lead times.}

    \label{tab:complete_weatherbench2_a}

    \begingroup
    \scriptsize
    \setlength{\tabcolsep}{1.2pt}
    \renewcommand{\arraystretch}{1.05}

    \begin{adjustbox}{
        max totalsize={\textheight}{0.95\textwidth},
        center
    }
    \begin{tabular}{ll*{10}{ccc}}
        \toprule

        \multirow{2}{*}{\textbf{Variable}}
        & \multirow{2}{*}{\textbf{Model}}
        & \multicolumn{3}{c}{\textbf{Day 1}}
        & \multicolumn{3}{c}{\textbf{Day 2}}
        & \multicolumn{3}{c}{\textbf{Day 3}}
        & \multicolumn{3}{c}{\textbf{Day 4}}
        & \multicolumn{3}{c}{\textbf{Day 5}}
        & \multicolumn{3}{c}{\textbf{Day 6}}
        & \multicolumn{3}{c}{\textbf{Day 7}}
        & \multicolumn{3}{c}{\textbf{Day 8}}
        & \multicolumn{3}{c}{\textbf{Day 9}}
        & \multicolumn{3}{c}{\textbf{Day 10}}
        \\

        \cmidrule(lr){3-5}
        \cmidrule(lr){6-8}
        \cmidrule(lr){9-11}
        \cmidrule(lr){12-14}
        \cmidrule(lr){15-17}
        \cmidrule(lr){18-20}
        \cmidrule(lr){21-23}
        \cmidrule(lr){24-26}
        \cmidrule(lr){27-29}
        \cmidrule(lr){30-32}

        &
        & CRPS & RMSE & SSR
        & CRPS & RMSE & SSR
        & CRPS & RMSE & SSR
        & CRPS & RMSE & SSR
        & CRPS & RMSE & SSR
        & CRPS & RMSE & SSR
        & CRPS & RMSE & SSR
        & CRPS & RMSE & SSR
        & CRPS & RMSE & SSR
        & CRPS & RMSE & SSR
        \\
        \midrule

        \multirow{7}{*}{$z500$}
        & IFS ENS
        & 22.38 & 42.55 & 0.9425 
        & 37.94 & 80.08 & 0.8963 
        & 58.25 & 132.20 & 0.9234       
        & 83.99 & 199.20 & 0.9568       
        & 114.90 & 277.46 & 0.9850       
        & 148.52 & 359.67 & 1.0034       
        & 182.07 & 439.83 & 1.0150       
        & 213.10 & 511.64 & 1.0199       
        & 239.97 & 572.14 & 1.0203       
        & 262.43 & 621.59 & 1.0195 \\      
        & ArchesWG
        & 21.15 & 41.91 & 1.0394 
        & 35.90 & 78.36 & 1.0969 
        & 55.80 & 130.08 & 1.0978       
        & 81.12 & 196.36 & 1.0839       
        & 110.79 & 272.39 & 1.0660       
        & 142.75 & 351.64 & 1.0494       
        & 174.79 & 428.73 & 1.0373       
        & 204.96 & 499.62 & 1.0300       
        & 231.74 & 560.75 & 1.0246       
        & 254.06 & 610.35 & 1.0189 \\      
        & NeuralGCM
        & 22.88 & 43.99 & 0.8818 
        & 36.22 & 77.10 & 0.8430 
        & 54.90 & 126.19 & 0.8591       
        & 79.29 & 190.66 & 0.8841       
        & 108.37 & 266.20 & 0.9078       
        & 140.46 & 345.86 & 0.9272       
        & 172.81 & 424.07 & 0.9451       
        & 203.53 & 495.48 & 0.9595       
        & 230.53 & 556.35 & 0.9689       
        & 253.46 & 606.84 & 0.9758 \\      
        & GenCast
        & 20.24 & 39.30 & 1.0387 
        & 34.87 & 74.17 & 1.1061 
        & 54.25 & 123.48 & 1.1189 
        & 78.91 & 187.27 & 1.1114 
        & 108.3 & 262.36 & 1.0992 
        & 140.27 & 342.04 & 1.0841 
        & 172.68 & 420.47 & 1.0699 
        & 203.83 & 493.80 & 1.0602 
        & 231.12 & 556.24 & 1.0487
        & 253.63 & 606.52 & 1.0361 \\
        & UCast
        & 20.28 & 39.72 & 0.8635
        & 35.36 & 75.84 & 0.8157
        & 55.32 & 126.76 & 0.8183
        & 80.65 & 192.28 & 0.8339
        & 110.85 & 268.88 & 0.8549
        & 143.16 & 348.73 & 0.8806
        & 175.64 & 426.93 & 0.9026
        & 206.77 & 499.66 & 0.9194
        & 234.25 & 561.95 & 0.9351
        & 257.25 & 612.30 & 0.9504 \\
        & Hyan
        & 20.85 & 40.61 & 1.1165 
        & 35.54 & 75.45 & 1.1120 
        & 55.17 & 125.38 & 1.1078 
        & 80.02 & 189.29 & 1.1007 
        & 109.82 & 264.82 & 1.0834 
        & 142.26 & 345.32 & 1.0653 
        & 175.21 & 425.15 & 1.0465 
        & 206.56 & 498.58 & 1.0297 
        & 234.11 & 560.49 & 1.0210 
        & 257.12 & 610.79 & 1.0156 \\
        & Hyan DE
        & 20.56 & 40.17 & 1.1353 
        & 34.95 & 74.65 & 1.1330 
        & 54.29 & 124.29 & 1.1276 
        & 78.87 & 188.10 & 1.1184 
        & 108.31 & 263.06 & 1.1019 
        & 140.53 & 343.14 & 1.0834 
        & 173.33 & 422.81 & 1.0631 
        & 204.53 & 496.05 & 1.0458 
        & 231.84 & 557.77 & 1.0371 
        & 254.57 & 607.82 & 1.0312 \\
        \midrule
        \addlinespace[2pt]

        \multirow{7}{*}{$q850$}
        & IFS ENS
        & 295.81 & 646.32 & 1.0200 
        & 397.90 & 857.63 & 1.0515 
        & 467.98 & 998.98 & 1.0323 
        & 529.09 & 1117.91 & 1.0207 
        & 586.08 & 1224.78 & 1.0130 
        & 638.03 & 1318.43 & 1.0069 
        & 684.33 & 1400.10 & 1.0029 
        & 724.34 & 1469.36 & 0.9996 
        & 757.53 & 1525.99 & 0.9966 
        & 783.69 & 1569.87 & 0.9930 \\
        & ArchesWG
        & 294.14 & 629.53 & 0.9902 
        & 375.80 & 811.28 & 0.9947 
        & 440.49 & 948.84 & 0.9969 
        & 501.23 & 1071.19 & 1.0010 
        & 560.05 & 1184.19 & 1.0040 
        & 615.48 & 1287.05 & 1.0058 
        & 666.25 & 1378.95 & 1.0075 
        & 711.19 & 1458.46 & 1.0091 
        & 748.86 & 1523.98 & 1.0092 
        & 779.55 & 1576.50 & 1.0088 \\
        & NeuralGCM
        & 329.70 & 666.73 & 1.3556 
        & 402.33 & 839.65 & 1.1725 
        & 461.62 & 970.44 & 1.0927 
        & 519.10 & 1089.03 & 1.0584 
        & 576.13 & 1200.64 & 1.0438 
        & 630.42 & 1302.82 & 1.0381 
        & 679.94 & 1393.25 & 1.0365 
        & 723.29 & 1470.75 & 1.0372 
        & 759.76 & 1534.84 & 1.0380 
        & 790.01 & 1587.38 & 1.0396 \\
        & GenCast
        & 274.65 & 596.24 & 1.0561 
        & 371.38 & 809.48 & 1.0496 
        & 441.25 & 955.29 & 1.0415 
        & 503.69 & 1078.55 & 1.0377 
        & 563.52 & 1191.85 & 1.0365 
        & 619.21 & 1294.04 & 1.0342 
        & 669.64 & 1383.74 & 1.0308 
        & 714.10 & 1461.67 & 1.0277 
        & 751.43 & 1526.46 & 1.0237 
        & 781.90 & 1578.60 & 1.0196 \\
        & UCast
        & 288.22 & 615.90 & 0.9309
        & 379.71 & 816.54 & 0.8985
        & 448.40 & 959.40 & 0.8902
        & 510.59 & 1082.27 & 0.8927
        & 570.35 & 1195.16 & 0.9004
        & 626.08 & 1297.10 & 0.9117
        & 676.24 & 1387.00 & 0.9240
        & 721.55 & 1467.62 & 0.9330
        & 760.13 & 1535.39 & 0.9409
        & 791.41 & 1589.29 & 0.9493 \\
        & Hyan
        & 299.18 & 637.38 & 0.8617 
        & 384.70 & 830.88 & 0.9290 
        & 449.32 & 969.00 & 0.9684 
        & 509.24 & 1089.56 & 0.9869 
        & 567.17 & 1200.91 & 0.9946 
        & 621.81 & 1302.17 & 0.9966 
        & 671.62 & 1391.65 & 0.9963 
        & 716.05 & 1470.49 & 0.9933 
        & 754.04 & 1536.90 & 0.9902 
        & 785.09 & 1590.52 & 0.9879 \\
        & Hyan DE
        & 299.16 & 637.25 & 0.8626 
        & 384.42 & 830.28 & 0.9309 
        & 448.94 & 968.23 & 0.9707 
        & 508.59 & 1088.34 & 0.9907 
        & 566.29 & 1199.23 & 0.9992 
        & 620.75 & 1300.07 & 1.0023 
        & 670.58 & 1389.96 & 1.0020 
        & 715.34 & 1469.39 & 0.9988 
        & 753.02 & 1534.88 & 0.9963 
        & 783.99 & 1588.31 & 0.9942 \\
        \midrule
        \addlinespace[2pt]

        \multirow{7}{*}{$u850$}
        & IFS ENS
        & 0.5937 & 1.1463 & 1.0171 
        & 0.8262 & 1.6278 & 1.0084 
        & 1.0511 & 2.1111 & 0.9991 
        & 1.2859 & 2.6185 & 1.0042 
        & 1.5312 & 3.1360 & 1.0141 
        & 1.7678 & 3.6175 & 1.0197 
        & 1.9845 & 4.0450 & 1.0235 
        & 2.1732 & 4.4066 & 1.0255 
        & 2.3270 & 4.6950 & 1.0258 
        & 2.4479 & 4.9168 & 1.0251 \\
        & ArchesWG
        & 0.6023 & 1.1632 & 0.9948 
        & 0.7890 & 1.5645 & 1.0192 
        & 0.9882 & 2.0141 & 1.0260 
        & 1.2099 & 2.5080 & 1.0251 
        & 1.4443 & 3.0163 & 1.0233 
        & 1.6761 & 3.4970 & 1.0192 
        & 1.8936 & 3.9318 & 1.0165 
        & 2.0858 & 4.3015 & 1.0152 
        & 2.2465 & 4.5998 & 1.0141 
        & 2.3738 & 4.8300 & 1.0125 \\
        & NeuralGCM
        & 0.6584 & 1.2388 & 1.2603 
        & 0.8278 & 1.6087 & 1.0923 
        & 1.0149 & 2.0345 & 1.0254 
        & 1.2281 & 2.5148 & 1.0007 
        & 1.4571 & 3.0139 & 0.9940 
        & 1.6857 & 3.4928 & 0.9949 
        & 1.9024 & 3.9284 & 1.0009 
        & 2.0928 & 4.2971 & 1.0060 
        & 2.2525 & 4.5930 & 1.0100 
        & 2.3828 & 4.8295 & 1.0140 \\
        & GenCast
        & 0.5423 & 1.0464 & 1.0587 
        & 0.7552 & 1.4932 & 1.0778 
        & 0.9647 & 1.9556 & 1.0787 
        & 1.1905 & 2.4545 & 1.0727 
        & 1.4294 & 2.9698 & 1.0662 
        & 1.6646 & 3.4550 & 1.0560 
        & 1.8856 & 3.8976 & 1.0485 
        & 2.0836 & 4.2804 & 1.0431 
        & 2.2474 & 4.5864 & 1.0363 
        & 2.3776 & 4.8242 & 1.0303 \\
        & UCast
        & 0.5577 & 1.0774 & 0.9510
        & 0.7638 & 1.5099 & 0.9041
        & 0.9746 & 1.9764 & 0.8910
        & 1.2038 & 2.4826 & 0.8946
        & 1.4468 & 3.0069 & 0.9043
        & 1.6843 & 3.4983 & 0.9203
        & 1.9055 & 3.9422 & 0.9344
        & 2.1036 & 4.3235 & 0.9448
        & 2.2682 & 4.6298 & 0.9548
        & 2.3995 & 4.8676 & 0.9638 \\
        & Hyan
        & 0.5728 & 1.1061 & 0.9741 
        & 0.7698 & 1.5270 & 1.0246 
        & 0.9731 & 1.9847 & 1.0445 
        & 1.1961 & 2.4817 & 1.0468 
        & 1.4339 & 2.9974 & 1.0381 
        & 1.6693 & 3.4872 & 1.0285 
        & 1.8927 & 3.9360 & 1.0158 
        & 2.0913 & 4.3187 & 1.0047 
        & 2.2535 & 4.6181 & 0.9987 
        & 2.3840 & 4.8552 & 0.9931 \\
        & Hyan DE
        & 0.5720 & 1.1048 & 0.9780 
        & 0.7675 & 1.5225 & 1.0318 
        & 0.9699 & 1.9779 & 1.0538 
        & 1.1920 & 2.4736 & 1.0577 
        & 1.4270 & 2.9827 & 1.0521 
        & 1.6616 & 3.4709 & 1.0426 
        & 1.8840 & 3.9185 & 1.0298 
        & 2.0825 & 4.3017 & 1.0190 
        & 2.2447 & 4.6018 & 1.0125 
        & 2.3751 & 4.8382 & 1.0071 \\
        \midrule
        \addlinespace[2pt]

        \multirow{7}{*}{$v850$}
        & IFS ENS
        & 0.6003 & 1.1665 & 1.0268 
        & 0.8226 & 1.6413 & 1.0128 
        & 1.0365 & 2.1213 & 1.0034 
        & 1.2686 & 2.6419 & 1.0117 
        & 1.5084 & 3.1667 & 1.0190 
        & 1.7389 & 3.6559 & 1.0242 
        & 1.9505 & 4.0907 & 1.0284 
        & 2.1308 & 4.4505 & 1.0307 
        & 2.2697 & 4.7215 & 1.0294 
        & 2.3731 & 4.9212 & 1.0270 \\
        & ArchesWG
        & 0.6129 & 1.1895 & 0.9908 
        & 0.7952 & 1.5918 & 1.0152 
        & 0.9904 & 2.0446 & 1.0239 
        & 1.2095 & 2.5510 & 1.0272 
        & 1.4422 & 3.0710 & 1.0252 
        & 1.6672 & 3.5533 & 1.0188 
        & 1.8746 & 3.9870 & 1.0153 
        & 2.0540 & 4.3480 & 1.0132 
        & 2.1994 & 4.6303 & 1.0101 
        & 2.3133 & 4.8480 & 1.0090 \\
        & NeuralGCM
        & 0.6619 & 1.2560 & 1.2480 
        & 0.8249 & 1.6224 & 1.0859 
        & 1.0086 & 2.0534 & 1.0222 
        & 1.2205 & 2.5471 & 0.9992 
        & 1.4486 & 3.0605 & 0.9932 
        & 1.6743 & 3.5513 & 0.9956 
        & 1.8838 & 3.9927 & 1.0025 
        & 2.0650 & 4.3582 & 1.0088 
        & 2.2104 & 4.6402 & 1.0120 
        & 2.3223 & 4.8523 & 1.0144 \\
        & GenCast
        & 0.5517 & 1.0693 & 1.0631 
        & 0.7601 & 1.5172 & 1.0782 
        & 0.9653 & 1.9822 & 1.0797 
        & 1.1886 & 2.4916 & 1.0766 
        & 1.4253 & 3.0191 & 1.0709 
        & 1.6576 & 3.5160 & 1.0612 
        & 1.8709 & 3.9610 & 1.0529 
        & 2.0571 & 4.3370 & 1.0458 
        & 2.2049 & 4.6233 & 1.0362 
        & 2.3188 & 4.8433 & 1.0292 \\
        & UCast
        & 0.5669 & 1.1005 & 0.9565
        & 0.7691 & 1.5363 & 0.9118
        & 0.9752 & 2.0042 & 0.8977
        & 1.2006 & 2.5181 & 0.8989
        & 1.4416 & 3.0539 & 0.9066
        & 1.6721 & 3.5500 & 0.9236
        & 1.8823 & 3.9886 & 0.9401
        & 2.0710 & 4.3678 & 0.9503
        & 2.2226 & 4.6629 & 0.9611
        & 2.3376 & 4.8820 & 0.9713 \\
        & Hyan
        & 0.5775 & 1.1221 & 0.9864 
        & 0.7717 & 1.5480 & 1.0323 
        & 0.9719 & 2.0119 & 1.0481 
        & 1.1918 & 2.5172 & 1.0501 
        & 1.4272 & 3.0438 & 1.0414 
        & 1.6580 & 3.5440 & 1.0307 
        & 1.8721 & 3.9905 & 1.0197 
        & 2.0599 & 4.3668 & 1.0085 
        & 2.2076 & 4.6535 & 1.0038 
        & 2.3215 & 4.8720 & 0.9996 \\
        & Hyan DE
        & 0.5767 & 1.1206 & 0.9910 
        & 0.7697 & 1.5440 & 1.0394 
        & 0.9688 & 2.0048 & 1.0579 
        & 1.1879 & 2.5090 & 1.0607 
        & 1.4212 & 3.0301 & 1.0539 
        & 1.6503 & 3.5250 & 1.0445 
        & 1.8641 & 3.9730 & 1.0324 
        & 2.0518 & 4.3515 & 1.0202 
        & 2.2002 & 4.6416 & 1.0150 
        & 2.3140 & 4.8586 & 1.0116 \\
        \midrule
        \addlinespace[2pt]

        \multirow{7}{*}{$t850$}
        & IFS ENS
        & 0.3253 & 0.6560 & 1.0743 
        & 0.4405 & 0.8973 & 1.1136 
        & 0.5395 & 1.1119 & 1.0847 
        & 0.6456 & 1.3507 & 1.0585 
        & 0.7640 & 1.6203 & 1.0439 
        & 0.8900 & 1.9047 & 1.0375 
        & 1.0167 & 2.1788 & 1.0343 
        & 1.1341 & 2.4229 & 1.0314 
        & 1.2381 & 2.6322 & 1.0295 
        & 1.3235 & 2.8005 & 1.0263 \\
        & ArchesWG
        & 0.2966 & 0.5953 & 1.0158 
        & 0.3810 & 0.7774 & 1.0397 
        & 0.4701 & 0.9818 & 1.0487 
        & 0.5764 & 1.2320 & 1.0490 
        & 0.6994 & 1.5183 & 1.0461 
        & 0.8302 & 1.8138 & 1.0398 
        & 0.9615 & 2.0980 & 1.0339 
        & 1.0859 & 2.3559 & 1.0306 
        & 1.1961 & 2.5758 & 1.0280 
        & 1.2887 & 2.7549 & 1.0253 \\
        & NeuralGCM
        & 0.3328 & 0.6578 & 1.2265 
        & 0.4137 & 0.8361 & 1.0779 
        & 0.4974 & 1.0271 & 1.0079 
        & 0.5975 & 1.2615 & 0.9785 
        & 0.7149 & 1.5361 & 0.9732 
        & 0.8418 & 1.8246 & 0.9763 
        & 0.9702 & 2.1039 & 0.9833 
        & 1.0914 & 2.3562 & 0.9911 
        & 1.2003 & 2.5759 & 0.9997 
        & 1.2930 & 2.7559 & 1.0062 \\
        & GenCast
        & 0.2694 & 0.5416 & 1.0770 
        & 0.3656 & 0.7461 & 1.0971 
        & 0.4586 & 0.9549 & 1.0979 
        & 0.5652 & 1.2017 & 1.0906 
        & 0.6873 & 1.4845 & 1.0818 
        & 0.8189 & 1.7826 & 1.0730 
        & 0.9521 & 2.0721 & 1.0638 
        & 1.0769 & 2.3317 & 1.0543 
        & 1.1879 & 2.5560 & 1.0465 
        & 1.2807 & 2.7374 & 1.0385 \\
        & UCast
        & 0.2788 & 0.5609 & 0.9125
        & 0.3730 & 0.7599 & 0.8538
        & 0.4683 & 0.9745 & 0.8384
        & 0.5780 & 1.2284 & 0.8476
        & 0.7040 & 1.5197 & 0.8634
        & 0.8374 & 1.8202 & 0.8834
        & 0.9695 & 2.1064 & 0.9044
        & 1.0955 & 2.3666 & 0.9205
        & 1.2099 & 2.5963 & 0.9314
        & 1.3060 & 2.7817 & 0.9413 \\
        & Hyan
        & 0.2939 & 0.5871 & 0.9419 
        & 0.3822 & 0.7777 & 0.9777 
        & 0.4711 & 0.9808 & 1.0082 
        & 0.5756 & 1.2259 & 1.0258 
        & 0.6971 & 1.5096 & 1.0288 
        & 0.8277 & 1.8073 & 1.0244 
        & 0.9588 & 2.0938 & 1.0179 
        & 1.0841 & 2.3557 & 1.0094 
        & 1.1968 & 2.5836 & 1.0012 
        & 1.2916 & 2.7685 & 0.9959 \\
        & Hyan DE
        & 0.2933 & 0.5860 & 0.9452 
        & 0.3805 & 0.7746 & 0.9841 
        & 0.4687 & 0.9761 & 1.0167 
        & 0.5725 & 1.2198 & 1.0357 
        & 0.6928 & 1.5005 & 1.0406 
        & 0.8226 & 1.7961 & 1.0366 
        & 0.9542 & 2.0843 & 1.0287 
        & 1.0797 & 2.3473 & 1.0193 
        & 1.1920 & 2.5737 & 1.0105 
        & 1.2859 & 2.7569 & 1.0048 \\

        \bottomrule
    \end{tabular}
    \end{adjustbox}
    \endgroup
\end{sidewaystable*}

\begin{sidewaystable*}[p]
    \centering
    \caption{\textbf{Complete results on WeatherBench2 (2/2).}
2\,m temperature, 10\,m wind, and mean sea level pressure.
Forecast performance is reported at all 10 lead times.}

    \label{tab:complete_weatherbench2_b}

    \begingroup
    \scriptsize
    \setlength{\tabcolsep}{1.2pt}
    \renewcommand{\arraystretch}{1.05}

    \begin{adjustbox}{
        max totalsize={\textheight}{0.95\textwidth},
        center
    }
    \begin{tabular}{ll*{10}{ccc}}
        \toprule

        \multirow{2}{*}{\textbf{Variable}}
        & \multirow{2}{*}{\textbf{Model}}
        & \multicolumn{3}{c}{\textbf{Day 1}}
        & \multicolumn{3}{c}{\textbf{Day 2}}
        & \multicolumn{3}{c}{\textbf{Day 3}}
        & \multicolumn{3}{c}{\textbf{Day 4}}
        & \multicolumn{3}{c}{\textbf{Day 5}}
        & \multicolumn{3}{c}{\textbf{Day 6}}
        & \multicolumn{3}{c}{\textbf{Day 7}}
        & \multicolumn{3}{c}{\textbf{Day 8}}
        & \multicolumn{3}{c}{\textbf{Day 9}}
        & \multicolumn{3}{c}{\textbf{Day 10}}
        \\

        \cmidrule(lr){3-5}
        \cmidrule(lr){6-8}
        \cmidrule(lr){9-11}
        \cmidrule(lr){12-14}
        \cmidrule(lr){15-17}
        \cmidrule(lr){18-20}
        \cmidrule(lr){21-23}
        \cmidrule(lr){24-26}
        \cmidrule(lr){27-29}
        \cmidrule(lr){30-32}

        &
        & CRPS & RMSE & SSR
        & CRPS & RMSE & SSR
        & CRPS & RMSE & SSR
        & CRPS & RMSE & SSR
        & CRPS & RMSE & SSR
        & CRPS & RMSE & SSR
        & CRPS & RMSE & SSR
        & CRPS & RMSE & SSR
        & CRPS & RMSE & SSR
        & CRPS & RMSE & SSR
        \\
        \midrule

        \multirow{7}{*}{$t2m$}
        & IFS ENS
        & 0.2713 & 0.5655 & 1.2346 
        & 0.3432 & 0.7215 & 1.2081 
        & 0.3996 & 0.8624 & 1.1482 
        & 0.4600 & 1.0228 & 1.1031 
        & 0.5266 & 1.2074 & 1.0764 
        & 0.5980 & 1.4011 & 1.0611 
        & 0.6687 & 1.5851 & 1.0501 
        & 0.7352 & 1.7504 & 1.0435 
        & 0.7938 & 1.8922 & 1.0392 
        & 0.8415 & 2.0066 & 1.0336 \\
        & ArchesWG
        & 0.2445 & 0.5414 & 1.2443 
        & 0.3062 & 0.6814 & 1.2122 
        & 0.3662 & 0.8322 & 1.1765 
        & 0.4323 & 1.0069 & 1.1395 
        & 0.5061 & 1.2057 & 1.1110 
        & 0.5841 & 1.4134 & 1.0918 
        & 0.6600 & 1.6080 & 1.0761 
        & 0.7311 & 1.7808 & 1.0645 
        & 0.7940 & 1.9284 & 1.0569 
        & 0.8468 & 2.0485 & 1.0505 \\
        \WeatherModelRow{NeuralGCM}
        & GenCast
        & 0.2086 & 0.4934 & 1.0559 
        & 0.2808 & 0.6499 & 1.0914 
        & 0.3425 & 0.8010 & 1.1014 
        & 0.4083 & 0.9717 & 1.0928 
        & 0.4820 & 1.1672 & 1.0819 
        & 0.5608 & 1.3758 & 1.0733 
        & 0.6386 & 1.5757 & 1.0640 
        & 0.7107 & 1.7505 & 1.0531 
        & 0.7747 & 1.9010 & 1.0441 
        & 0.8275 & 2.0222 & 1.0347 \\
        & UCast
        & 0.3159 & 0.7141 & 0.7325
        & 0.4108 & 0.9065 & 0.6838
        & 0.4846 & 1.0667 & 0.6878
        & 0.5567 & 1.2358 & 0.7225
        & 0.6340 & 1.4259 & 0.7635
        & 0.7144 & 1.6279 & 0.7987
        & 0.7915 & 1.8176 & 0.8285
        & 0.8624 & 1.9859 & 0.8496
        & 0.9252 & 2.1300 & 0.8641
        & 0.9786 & 2.2493 & 0.8742 \\
        & Hyan
        & 0.2578 & 0.5662 & 0.8475 
        & 0.3240 & 0.7139 & 0.8740 
        & 0.3816 & 0.8573 & 0.9134 
        & 0.4444 & 1.0234 & 0.9515 
        & 0.5155 & 1.2172 & 0.9747 
        & 0.5921 & 1.4236 & 0.9837 
        & 0.6675 & 1.6181 & 0.9882 
        & 0.7387 & 1.7935 & 0.9875 
        & 0.8013 & 1.9432 & 0.9866 
        & 0.8543 & 2.0666 & 0.9860 \\
        & Hyan DE
        & 0.2569 & 0.5640 & 0.8516 
        & 0.3224 & 0.7100 & 0.8813 
        & 0.3793 & 0.8511 & 0.9233 
        & 0.4414 & 1.0147 & 0.9632 
        & 0.5118 & 1.2058 & 0.9868 
        & 0.5878 & 1.4104 & 0.9952 
        & 0.6634 & 1.6065 & 0.9969 
        & 0.7344 & 1.7812 & 0.9968 
        & 0.7969 & 1.9304 & 0.9957 
        & 0.8492 & 2.0517 & 0.9944 \\
        \midrule
        \addlinespace[2pt]

        \multirow{7}{*}{$u10$}
        & IFS ENS
        & 0.4055 & 0.8111 & 1.0048 
        & 0.5431 & 1.1310 & 0.9815 
        & 0.6861 & 1.4701 & 0.9788 
        & 0.8426 & 1.8324 & 0.9905 
        & 1.0074 & 2.1988 & 1.0039 
        & 1.1661 & 2.5333 & 1.0117 
        & 1.3099 & 2.8260 & 1.0166 
        & 1.4338 & 3.0679 & 1.0185 
        & 1.5335 & 3.2567 & 1.0188 
        & 1.6108 & 3.3999 & 1.0182 \\
        & ArchesWG
        & 0.3702 & 0.7431 & 1.0000 
        & 0.4913 & 1.0356 & 1.0290 
        & 0.6248 & 1.3660 & 1.0333 
        & 0.7749 & 1.7224 & 1.0279 
        & 0.9348 & 2.0847 & 1.0242 
        & 1.0909 & 2.4193 & 1.0182 
        & 1.2357 & 2.7169 & 1.0152 
        & 1.3614 & 2.9633 & 1.0133 
        & 1.4645 & 3.1579 & 1.0116 
        & 1.5458 & 3.3064 & 1.0098 \\
        \WeatherModelRow{NeuralGCM}
        & GenCast
        & 0.3316 & 0.6659 & 1.0496 
        & 0.4661 & 0.9814 & 1.0761 
        & 0.6044 & 1.3176 & 1.0782 
        & 0.7574 & 1.6782 & 1.0701 
        & 0.9214 & 2.0489 & 1.0638 
        & 1.0808 & 2.3897 & 1.0534 
        & 1.2293 & 2.6965 & 1.0466 
        & 1.3598 & 2.9533 & 1.0410 
        & 1.4648 & 3.1517 & 1.0332 
        & 1.5474 & 3.3030 & 1.0263 \\
        & UCast
        & 0.3990 & 0.7860 & 0.8583
        & 0.5453 & 1.1124 & 0.8371
        & 0.6972 & 1.4658 & 0.8476
        & 0.8603 & 1.8372 & 0.8732
        & 1.0304 & 2.2098 & 0.8990
        & 1.1912 & 2.5476 & 0.9251
        & 1.3331 & 2.8362 & 0.9475
        & 1.4565 & 3.0790 & 0.9608
        & 1.5555 & 3.2668 & 0.9718
        & 1.6326 & 3.4102 & 0.9784 \\
        & Hyan
        & 0.3535 & 0.7106 & 1.0126 
        & 0.4790 & 1.0112 & 1.0476 
        & 0.6137 & 1.3439 & 1.0600 
        & 0.7641 & 1.7020 & 1.0589 
        & 0.9273 & 2.0723 & 1.0455 
        & 1.0867 & 2.4160 & 1.0344 
        & 1.2358 & 2.7229 & 1.0212 
        & 1.3658 & 2.9789 & 1.0100 
        & 1.4694 & 3.1728 & 1.0053 
        & 1.5525 & 3.3261 & 1.0001 \\
        & Hyan DE
        & 0.3530 & 0.7097 & 1.0181 
        & 0.4779 & 1.0086 & 1.0550 
        & 0.6121 & 1.3400 & 1.0687 
        & 0.7618 & 1.6972 & 1.0702 
        & 0.9230 & 2.0625 & 1.0581 
        & 1.0819 & 2.4047 & 1.0468 
        & 1.2303 & 2.7108 & 1.0333 
        & 1.3604 & 2.9676 & 1.0221 
        & 1.4638 & 3.1614 & 1.0171 
        & 1.5460 & 3.3124 & 1.0123 \\
        \midrule
        \addlinespace[2pt]

        \multirow{7}{*}{$v10$}
        & IFS ENS
        & 0.4170 & 0.8408 & 1.0165 
        & 0.5596 & 1.1693 & 0.9846 
        & 0.7068 & 1.5164 & 0.9804 
        & 0.8701 & 1.8950 & 0.9934 
        & 1.0435 & 2.2793 & 1.0052 
        & 1.2121 & 2.6375 & 1.0124 
        & 1.3672 & 2.9544 & 1.0163 
        & 1.5020 & 3.2216 & 1.0197 
        & 1.6069 & 3.4235 & 1.0194 
        & 1.6850 & 3.5712 & 1.0172 \\
        & ArchesWG
        & 0.3871 & 0.7753 & 0.9945 
        & 0.5124 & 1.0776 & 1.0229 
        & 0.6501 & 1.4157 & 1.0293 
        & 0.8073 & 1.7902 & 1.0298 
        & 0.9775 & 2.1753 & 1.0278 
        & 1.1433 & 2.5312 & 1.0214 
        & 1.2956 & 2.8460 & 1.0156 
        & 1.4309 & 3.1151 & 1.0143 
        & 1.5409 & 3.3252 & 1.0124 
        & 1.6264 & 3.4846 & 1.0113 \\
        \WeatherModelRow{NeuralGCM}
        & GenCast
        & 0.3476 & 0.6968 & 1.0449 
        & 0.4863 & 1.0225 & 1.0685 
        & 0.6290 & 1.3670 & 1.0735 
        & 0.7890 & 1.7444 & 1.0714 
        & 0.9607 & 2.1332 & 1.0664 
        & 1.1308 & 2.4990 & 1.0578 
        & 1.2881 & 2.8244 & 1.0489 
        & 1.4287 & 3.1045 & 1.0433 
        & 1.5415 & 3.3190 & 1.0355 
        & 1.6270 & 3.4793 & 1.0282 \\
        & UCast
        & 0.4045 & 0.7956 & 0.8904
        & 0.5539 & 1.1365 & 0.8591
        & 0.7092 & 1.5038 & 0.8609
        & 0.8783 & 1.8948 & 0.8800
        & 1.0586 & 2.2933 & 0.9017
        & 1.2288 & 2.6539 & 0.9274
        & 1.3810 & 2.9666 & 0.9491
        & 1.5132 & 3.2281 & 0.9640
        & 1.6186 & 3.4288 & 0.9750
        & 1.6960 & 3.5748 & 0.9831 \\
        & Hyan
        & 0.3666 & 0.7372 & 1.0292 
        & 0.4975 & 1.0507 & 1.0577 
        & 0.6375 & 1.3938 & 1.0643 
        & 0.7953 & 1.7675 & 1.0608 
        & 0.9665 & 2.1551 & 1.0491 
        & 1.1358 & 2.5225 & 1.0368 
        & 1.2937 & 2.8495 & 1.0261 
        & 1.4340 & 3.1277 & 1.0141 
        & 1.5454 & 3.3399 & 1.0081 
        & 1.6312 & 3.5010 & 1.0036 \\
        & Hyan DE
        & 0.3660 & 0.7360 & 1.0339 
        & 0.4962 & 1.0478 & 1.0651 
        & 0.6357 & 1.3895 & 1.0736 
        & 0.7931 & 1.7629 & 1.0702 
        & 0.9628 & 2.1475 & 1.0595 
        & 1.1309 & 2.5101 & 1.0488 
        & 1.2882 & 2.8372 & 1.0371 
        & 1.4291 & 3.1178 & 1.0237 
        & 1.5414 & 3.3331 & 1.0168 
        & 1.6263 & 3.4916 & 1.0132 \\
        \midrule
        \addlinespace[2pt]

        \multirow{7}{*}{$mslp$}
        & IFS ENS
        & 31.62 & 62.58 & 1.0200 
        & 47.27 & 98.60 & 0.9487 
        & 65.94 & 146.22 & 0.9372 
        & 89.92 & 208.27 & 0.9577 
        & 118.65 & 280.52 & 0.9977 
        & 149.19 & 354.03 & 0.9827 
        & 178.69 & 423.91 & 1.0069 
        & 205.56 & 485.29 & 1.0112 
        & 228.43 & 536.23 & 1.0123 
        & 246.76 & 575.97 & 1.0100 \\
        & ArchesWG
        & 25.82 & 51.70 & 1.0424 
        & 40.25 & 87.19 & 1.0983 
        & 59.37 & 137.11 & 1.0913 
        & 83.70 & 200.56 & 1.0754 
        & 111.97 & 272.41 & 1.0611 
        & 141.75 & 344.85 & 1.0455 
        & 170.68 & 413.20 & 1.0337 
        & 197.34 & 474.39 & 1.0282 
        & 220.65 & 526.19 & 1.0245 
        & 239.52 & 567.14 & 1.0204 \\
        \WeatherModelRow{NeuralGCM}
        & GenCast
        & 24.55 & 48.56 & 1.0548 
        & 39.12 & 83.34 & 1.1102 
        & 57.71 & 131.16 & 1.1161 
        & 81.47 & 192.66 & 1.1073 
        & 109.61 & 264.07 & 1.0967 
        & 139.42 & 336.95 & 1.0794 
        & 168.86 & 406.35 & 1.0636 
        & 196.51 & 469.62 & 1.0542 
        & 220.17 & 522.12 & 1.0431 
        & 239.01 & 563.93 & 1.0324 \\
        & UCast
        & 28.60 & 56.19 & 0.7498
        & 46.43 & 96.54 & 0.7326
        & 67.84 & 149.27 & 0.7789
        & 93.72 & 214.34 & 0.8291
        & 123.91 & 289.12 & 0.8684
        & 154.32 & 362.74 & 0.9087
        & 183.28 & 431.41 & 0.9407
        & 210.20 & 492.99 & 0.9599
        & 233.51 & 544.52 & 0.9734
        & 252.20 & 585.42 & 0.9833 \\
        & Hyan
        & 25.51 & 51.09 & 1.1028 
        & 39.91 & 85.57 & 1.0991 
        & 58.76 & 134.17 & 1.0998 
        & 82.64 & 195.69 & 1.0942 
        & 111.07 & 267.26 & 1.0759 
        & 141.34 & 341.49 & 1.0583 
        & 171.31 & 412.43 & 1.0397 
        & 199.30 & 476.18 & 1.0237 
        & 223.12 & 528.56 & 1.0152 
        & 242.38 & 570.00 & 1.0091 \\
        & Hyan DE
        & 25.29 & 50.75 & 1.1166 
        & 39.39 & 84.68 & 1.1192 
        & 57.92 & 132.88 & 1.1198 
        & 81.51 & 194.12 & 1.1133 
        & 109.49 & 264.78 & 1.0959 
        & 139.44 & 338.15 & 1.0782 
        & 169.26 & 409.00 & 1.0580 
        & 197.04 & 472.80 & 1.0405 
        & 220.63 & 524.97 & 1.0323 
        & 239.77 & 566.31 & 1.0258 \\

        \bottomrule
    \end{tabular}
    \end{adjustbox}
    \endgroup
\end{sidewaystable*}

\section{Qualitative Analysis}
\begin{figure*}[t]
   \centering
   \includegraphics[width=\textwidth]{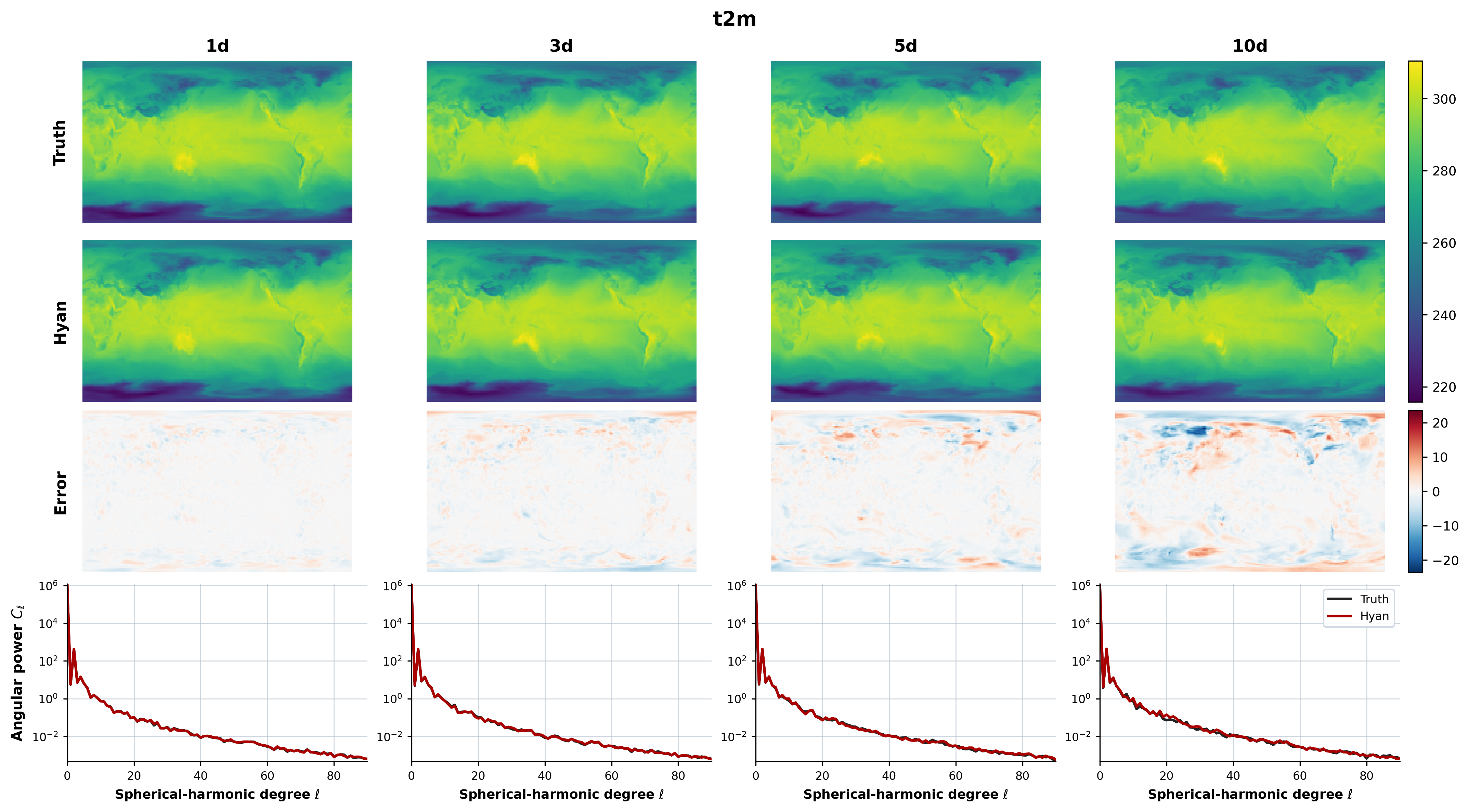}
   \caption{\textbf{Qualitative results for $t2m$.}
   Rows show the ground truth, Hyan forecasts, forecast errors, and
   spherical-harmonic angular power spectra for the forecast
   initialized at 00:00 UTC on November 1, 2020.}
   \label{fig:qualitative_0}
\end{figure*}

\begin{figure*}[t]
   \centering
   \includegraphics[width=\textwidth]{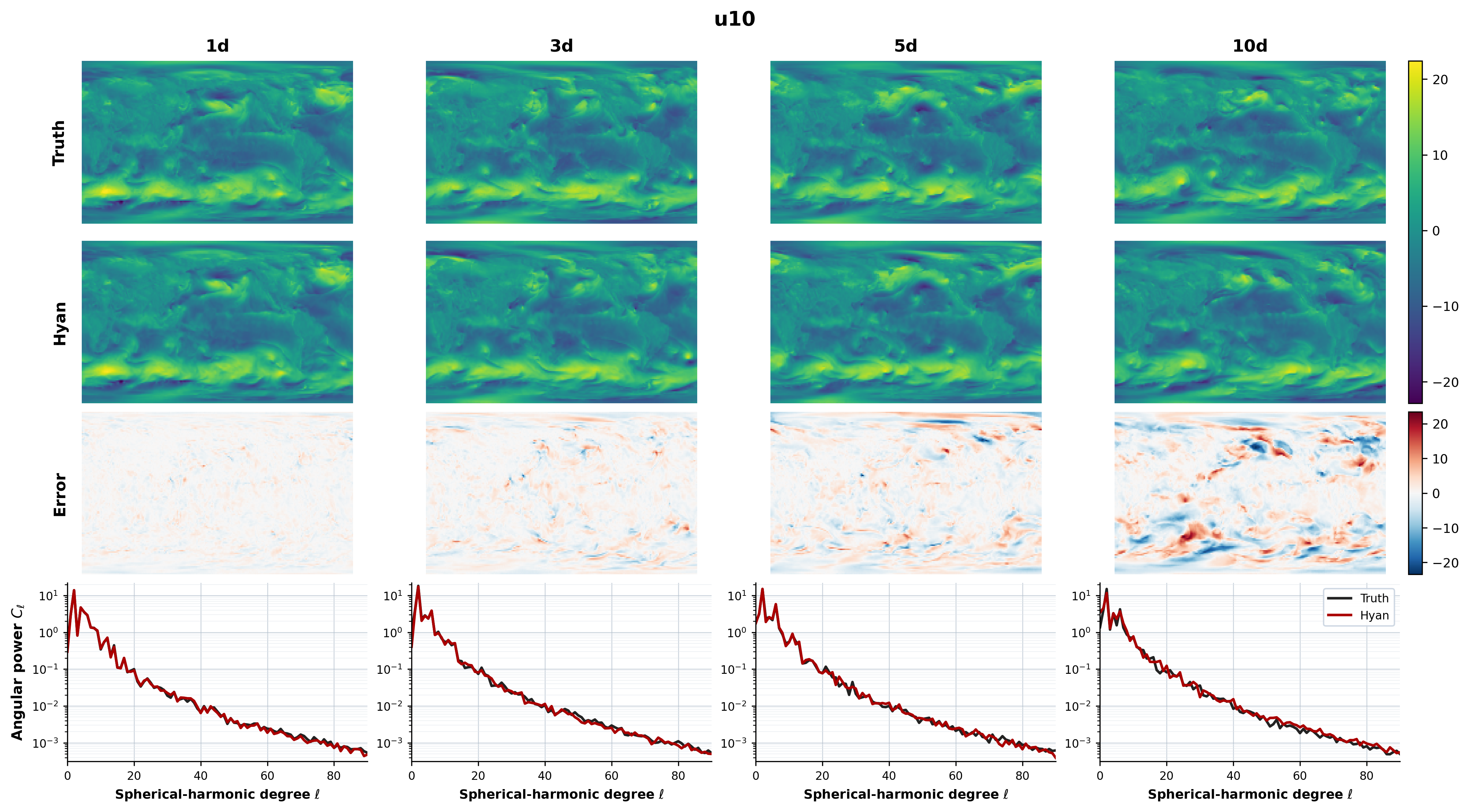}
   \caption{\textbf{Qualitative results for $u10$.}
   Same initialization and row layout as in
   Fig.~\ref{fig:qualitative_0}.}
   \label{fig:qualitative_1}
\end{figure*}

\begin{figure*}[h]
   \centering
   \includegraphics[width=\textwidth]{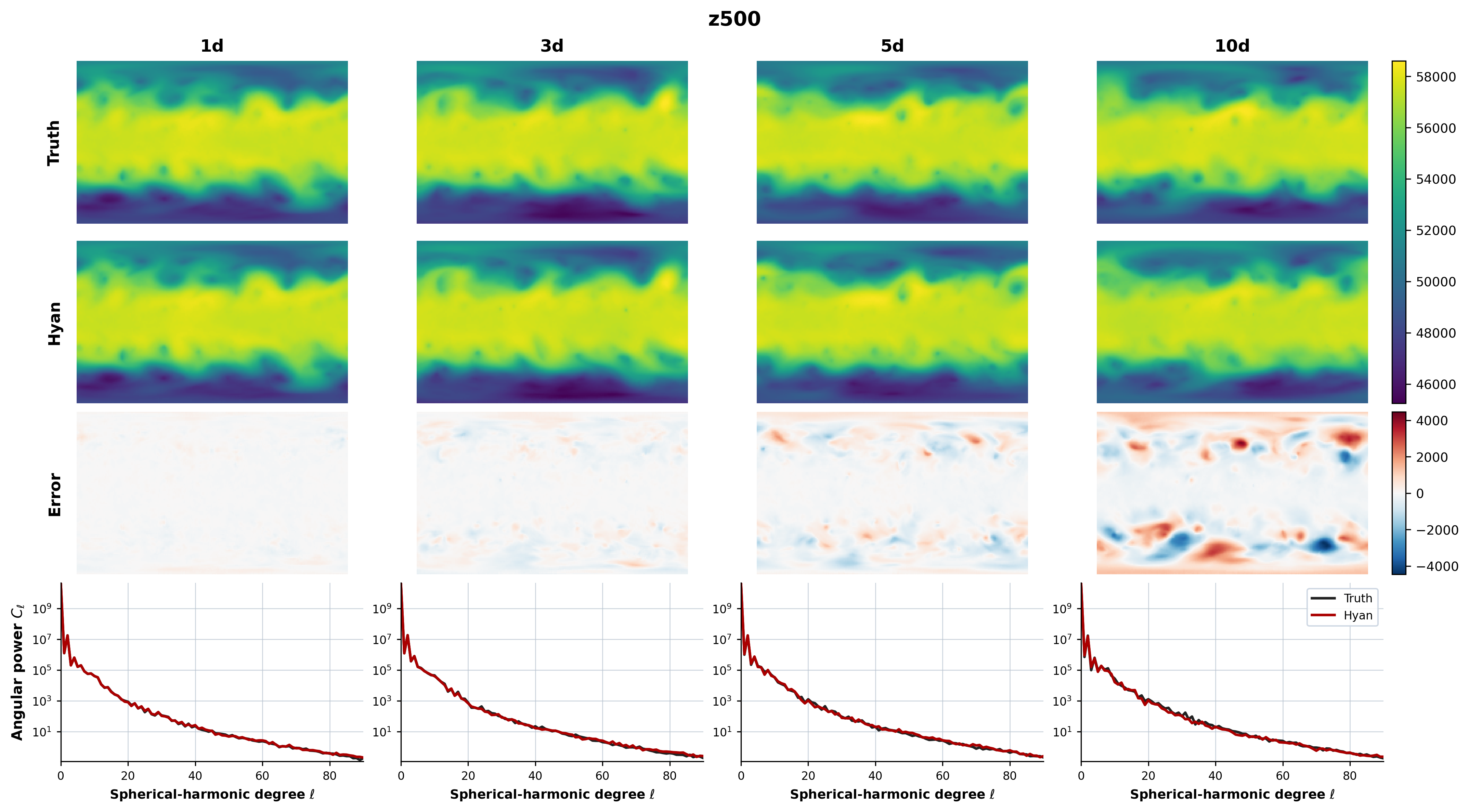}
   \caption{\textbf{Qualitative results for $z500$.}
   Same initialization and row layout as in
   Fig.~\ref{fig:qualitative_0}.}
   \label{fig:qualitative_2}
\end{figure*}

For the qualitative analysis, we conduct a case study using the forecast
initialized at 00:00 UTC on November 1, 2020. Figures~\ref{fig:qualitative_0}--\ref{fig:qualitative_3}
show the predicted fields, prediction errors, and corresponding
spherical-harmonic angular power spectra for $t2m$, $u10$, $z500$, and
$q850$, respectively. Across the four variables, the predictions
capture the principal spatial structures of the ground-truth fields. 
The angular power spectra of the predictions remain
close to those of the ground truth over the main resolved scales,
suggesting that the model reproduces the overall scale-dependent
structure of the atmospheric fields.

\begin{figure*}[h]
   \centering
   \includegraphics[width=\textwidth]{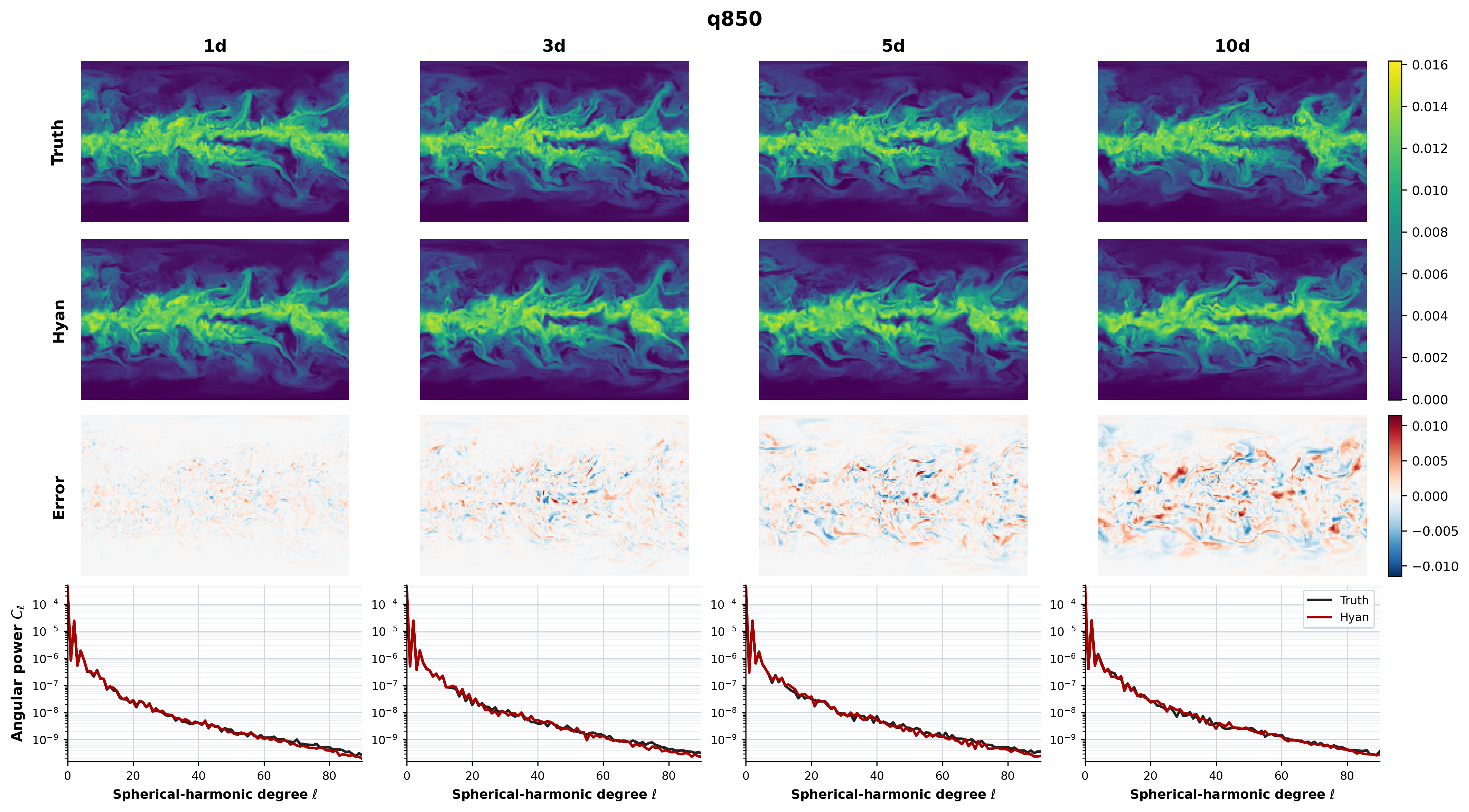}
   \caption{\textbf{Qualitative results for $q850$.}
   Same initialization and row layout as in
   Fig.~\ref{fig:qualitative_0}.}
   \label{fig:qualitative_3}
\end{figure*}

\begin{figure*}[p]
    \section{Additional Perturbation Intensity Visualizations}
    \ContinuedFloat
    \centering
    \captionsetup[subfigure]{skip=0pt, aboveskip=0pt}
    \setlength{\abovecaptionskip}{4pt}
    \setlength{\belowcaptionskip}{0pt}

    \begin{subfigure}[b]{0.8\textwidth}
        \centering
        \includegraphics[width=\linewidth]{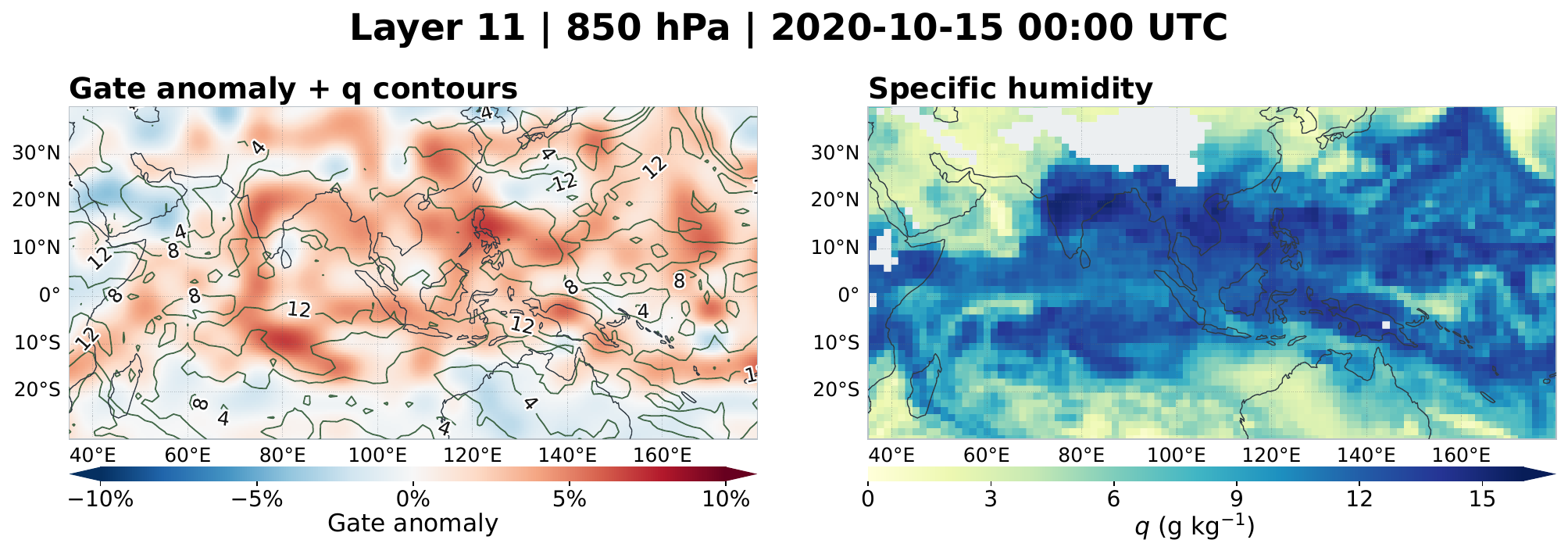}
        \caption{}
        \label{fig:vis_d}
    \end{subfigure}
    \par\vspace{2pt}

    \begin{subfigure}[b]{0.8\textwidth}
        \centering
        \includegraphics[width=\linewidth]{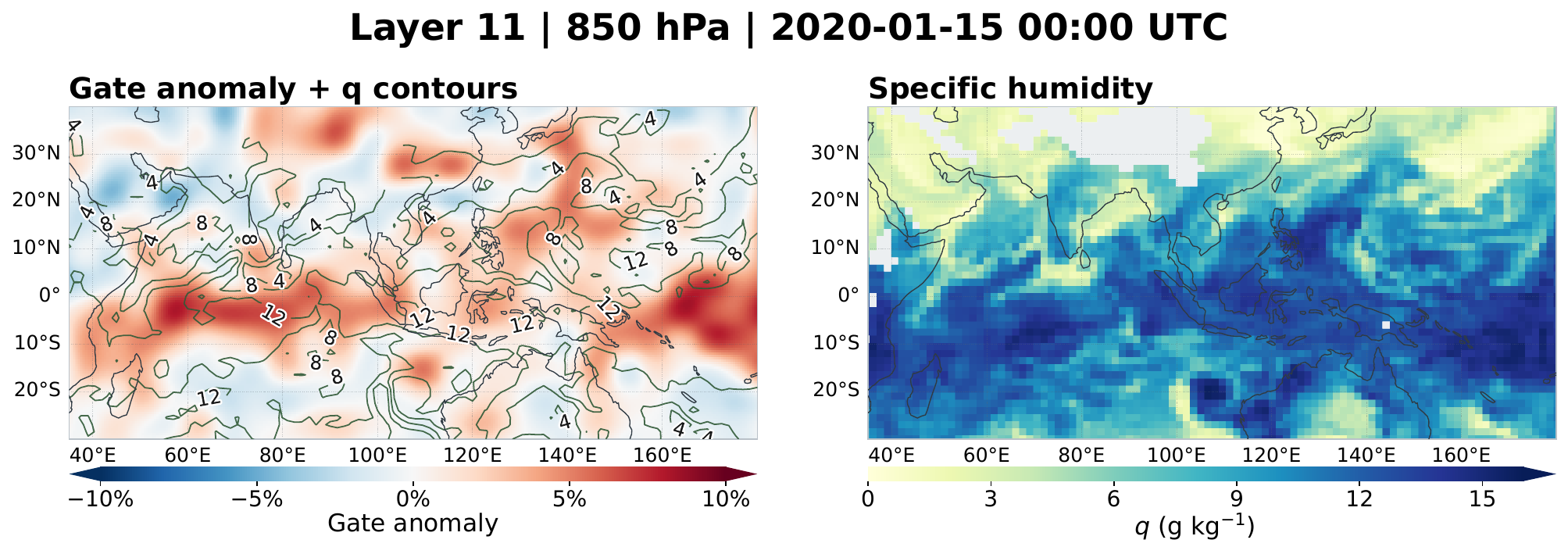}
        \caption{}
        \label{fig:vis_e}
    \end{subfigure}
    \par\vspace{2pt}

    \caption[]{\textbf{Noise mixing coefficient and specific humidity.} Spatial distributions of the noise mixing coefficient $\sqrt{\gamma}$, shown as anomalies on the left, and specific humidity $q$ on the right, at 850 hPa.
}
\end{figure*}

\begin{figure*}[p]
\label{fig:more_gate}
    \centering
    \captionsetup[subfigure]{skip=0pt, aboveskip=0pt}
    \setlength{\abovecaptionskip}{4pt}
    \setlength{\belowcaptionskip}{0pt}

    \begin{subfigure}[b]{0.8\textwidth}
        \centering
        \includegraphics[width=\linewidth]{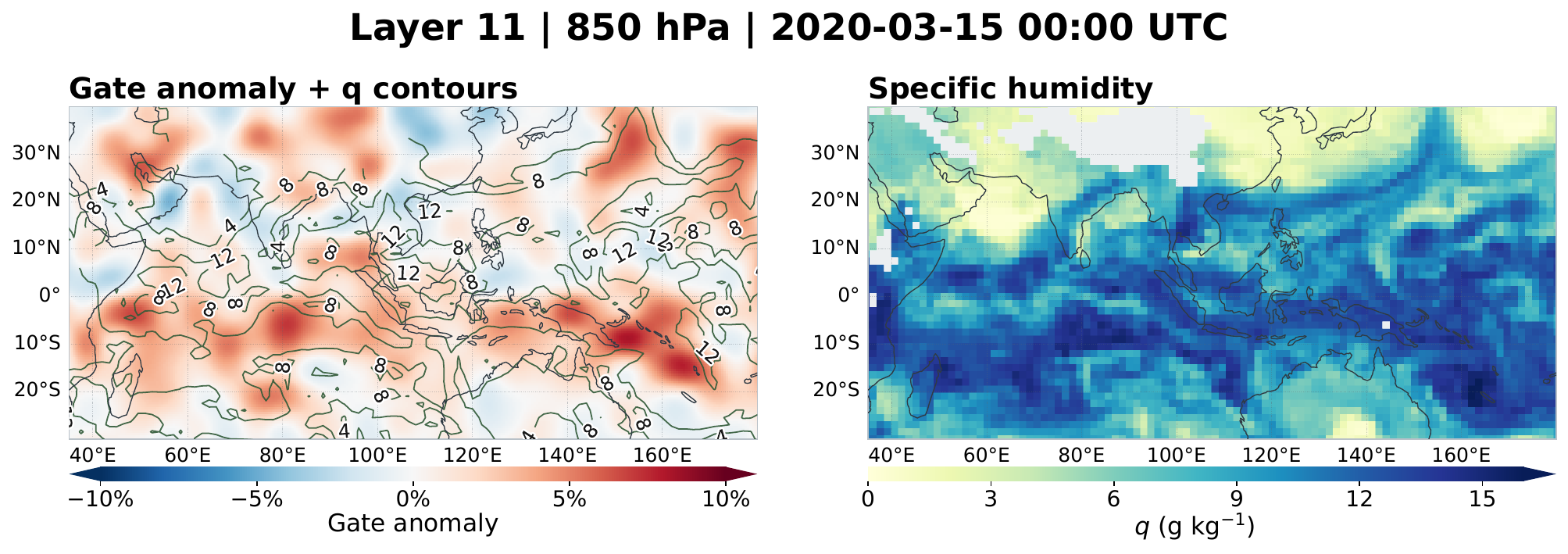}
        \caption{}
        \label{fig:vis_a}
    \end{subfigure}
    \par\vspace{2pt}

    \begin{subfigure}[b]{0.8\textwidth}
        \centering
        \includegraphics[width=\linewidth]{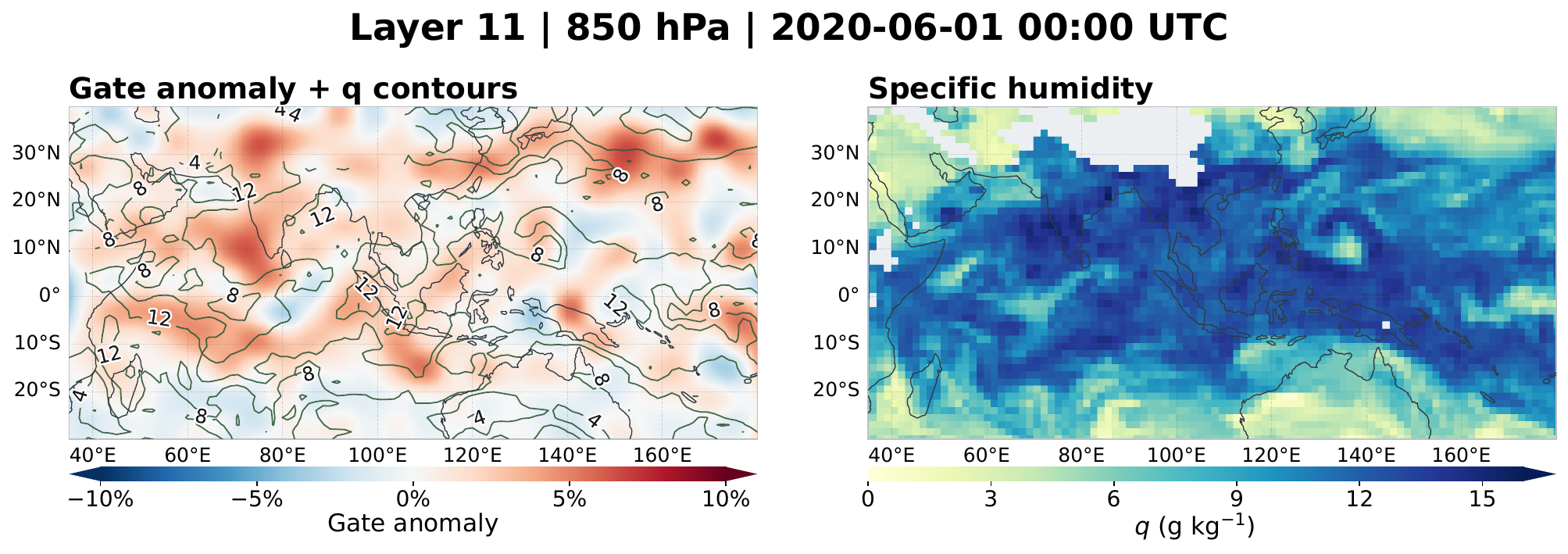}
        \caption{}
        \label{fig:vis_b}
    \end{subfigure}
    \par\vspace{2pt}

    \begin{subfigure}[b]{0.8\textwidth}
        \centering
        \includegraphics[width=\linewidth]{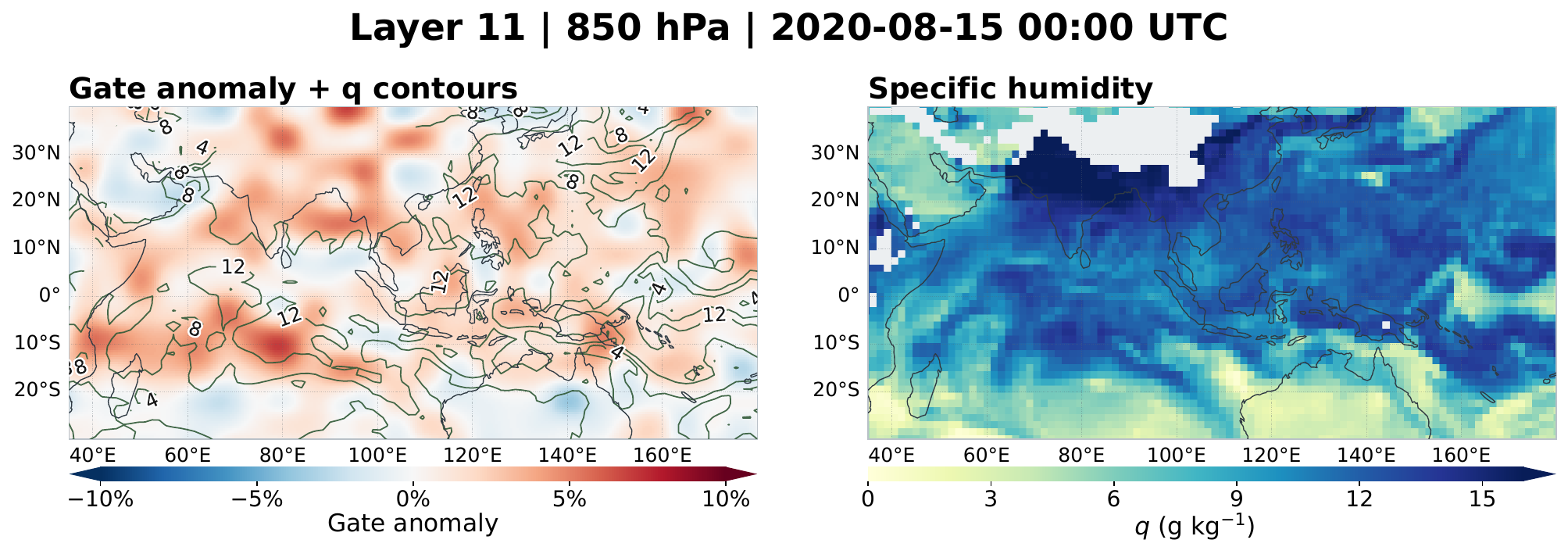}
        \caption{}
        \label{fig:vis_c}
    \end{subfigure}
    \par

    \caption{\textbf{Noise mixing coefficient and specific humidity.} Spatial distributions of the noise mixing coefficient $\sqrt{\gamma}$, shown as anomalies on the left, and specific humidity $q$ on the right, at 850 hPa.
}
    \label{fig:visualization_add}
\end{figure*}

\end{document}